%% file: main.tex
\documentclass[10pt,twocolumn,letterpaper]{article}
\usepackage[pagenumbers]{cvpr}
\input{preamble}
\definecolor{cvprblue}{rgb}{0.21,0.49,0.74}
\usepackage[pagebackref,breaklinks,colorlinks,allcolors=cvprblue]{hyperref}

\title{Solver-Free Adaptive Mesh Generation via Solution-Aware Sizing}
\input{authors}
\newcommand{\compositionTableLabel}{tab:composition}

\begin{document}
\maketitle
\input{sec/0_abstract}
\input{sec/1_intro}

\input{sec/2_related}
\input{sec/3_method}
\input{sec/4_experiments}
\input{sec/5_conclusion}
\FloatBarrier

\input{sec/llm_usage}
{\small
\bibliographystyle{ieeenat_fullname}
\bibliography{references}
}
\clearpage
\input{supplement}
\end{document}

%% file: preamble.tex
\usepackage[T1]{fontenc}
\usepackage{amsmath,amssymb}
\usepackage{graphicx}
\graphicspath{{figures/}}
\usepackage{booktabs}
\usepackage{multirow}
\usepackage{colortbl}
\usepackage{placeins}
\newcommand{\method}{MAAS}

%% file: authors.tex
\author{%
  Luping Li$^{1}$ \quad Xing Su$^{2}$ \quad Zhongming Jin$^{1}$ \quad Xian-Sheng Hua$^{1}$\\
  $^{1}$Tongji University, China \qquad $^{2}$Hohai University, China
}
\hypersetup{pdfauthor={Luping Li, Xing Su, Zhongming Jin, Xian-Sheng Hua}}

%% file: sec/0_abstract.tex
\begin{abstract}
Adaptive meshing improves finite element accuracy by concentrating elements where finer resolution matters most.
Where refinement is needed depends on both geometry and boundary conditions, yet conventional methods often discover it through repeated PDE solves.
We introduce Mesh Adaptation via Solution-Aware Sizing (\method{}), which jointly learns where to place sizing points and what local element size to assign to each point.
Training their positions and sizes together through sizing-field reconstruction lets a fixed number of points capture localized refinement and transitions in element size.
Given CAD geometry and boundary conditions, \method{} predicts the points and sizes in one pass, using a learned physical response to guide size prediction.
A standard mesh generator then builds the adaptive mesh without requiring an online PDE solve.
Across six 3D elasticity and heat-conduction benchmarks, \method{} reduces estimated discretization error by 14.75\% at matched element counts and cuts total mesh generation time by 66.1\% compared with the strongest learned baseline.
\method{} also lowers stress and heat-flux errors and generalizes to unseen combinations of geometry and boundary conditions.
\end{abstract}

%% file: sec/1_intro.tex
\begin{figure}[t]
    \centering
    \includegraphics[trim=40bp 4bp 40bp 0bp,clip,width=\columnwidth]{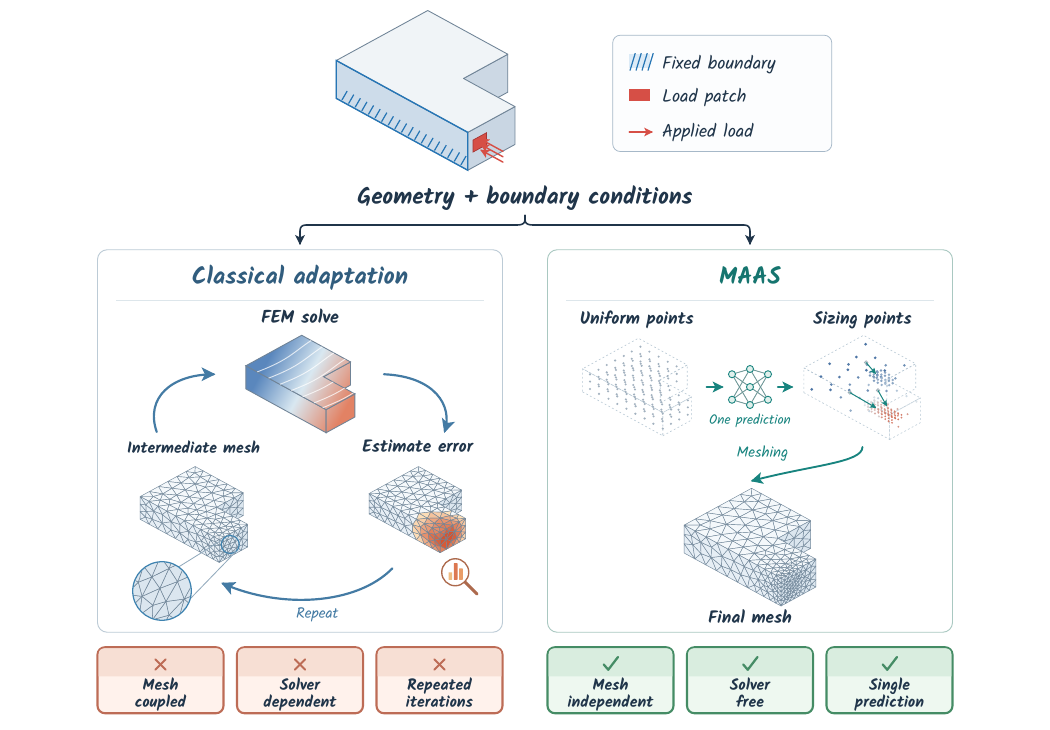}
    \caption{Conceptual comparison of classical error-driven adaptation and \method{}. Classical adaptation repeatedly solves the PDE, estimates error, and updates an intermediate mesh. \method{} jointly predicts sizing-point locations and target element sizes from geometry and boundary conditions in one neural pass, followed by conventional mesh generation. Warm colors indicate smaller target sizes.}
    \label{fig:teaser}
\end{figure}

\section{Introduction}
Finite element analysis converts a continuous physical problem into a discrete system through meshing. The distribution of mesh resolution determines both computational cost and solution accuracy. Coarse meshes miss important field variations, while uniformly fine meshes spend degrees of freedom throughout the domain. Adaptive mesh generation addresses this allocation problem through a spatial sizing field that specifies the desired local element size. At a fixed element budget, this field guides a standard mesh generator to allocate resolution where it most benefits solution accuracy.

Refinement demand depends jointly on geometry and physical boundary conditions. Geometry defines the domain and its structural features, while loads, constraints, and prescribed temperatures shape the physical response. The same CAD model can therefore require different refinement patterns under different boundary conditions. Direct solution-aware meshing learns this geometry--BC relationship to predict the required sizing field from the problem specification.

Geometry-based sizing rules provide inexpensive refinement cues, while classical error-driven adaptation uses repeated numerical solves and error estimation to determine where resolution is needed~\citep{ZZ,AinsworthOden,ChamoinLegoll2023,BeckerRannacher2001}. Learned methods accelerate adaptive mesh generation through different representations. LAMG maps coarse solution samples to a sizing field~\citep{LAMG}, and AMBER iteratively predicts target sizes on intermediate meshes~\citep{AMBER}. Direct non-iterative approaches also learn sizing from boundary-value problem descriptions~\citep{Legeland2025}. A central challenge for direct prediction is to allocate a finite spatial representation to the localized refinement and size transitions induced by each physical problem.

We represent the sizing field with a finite set of spatial sizing points, each carrying a target local element size. Point locations determine where the field is represented, and their associated values specify the desired mesh resolution. With a finite point budget, the spatial allocation of these points affects how accurately localized size variations and transitions can be captured. Uniformly distributed points assign the same representation density to regions with different sizing variation. Jointly learning point locations and sizing values adapts the representation density to localized refinement and size transitions in each input problem.

We present Mesh Adaptation via Solution-Aware Sizing (\method{}), a solver-free framework for adaptive volume mesh generation. A geometry-aware neural operator encodes CAD geometry and physical boundary conditions into a shared spatial representation. From geometry-derived seed points, the network jointly predicts sizing-point locations and target element sizes in a single forward pass. A differentiable field-reconstruction objective trains both outputs against expert sizing supervision. Within the same network, an FEM-supervised auxiliary branch predicts the physical response and conditions the sizing pathway. Geometry and boundary features directly condition both point-location and size prediction. The resulting point-based sizing representation is passed to a conventional mesh generator, with global size calibration matching a prescribed element budget.

Across six three-dimensional elasticity and heat-conduction benchmarks comprising 360 held-out CAD models, \method{} achieves lower mean final-mesh ZZ error estimates than all compared learned and geometry-based baselines at matched element budgets. Relative to AMBER, it reduces the mean ZZ estimate by 14.75\% and complete online generation time by 66.1\%, including budget calibration.
A separate 240-case heat-conduction study demonstrates zero-shot generalization to held-out structural compositions and boundary-condition combinations.

\paragraph{Contributions.}
\begin{itemize}
\item We formulate solver-free adaptive volume meshing as geometry- and boundary-conditioned prediction of a point-based sizing field, enabling conventional mesh generation from a single neural prediction.
\item We introduce jointly learned sizing-point locations and values, optimized through differentiable field reconstruction to capture localized refinement and size transitions with a finite spatial representation.
\item We develop a geometry- and boundary-conditioned neural operator with an FEM-supervised auxiliary response branch that supplies solution-aware information to sizing prediction.
\item We demonstrate consistent matched-budget gains in final-mesh accuracy and complete online efficiency across six three-dimensional elasticity and thermal benchmarks, together with zero-shot generalization to held-out geometric compositions and boundary-condition combinations.
\end{itemize}

%% file: sec/2_related.tex
\section{Related Work}\label{sec:related}
\paragraph{Solver-derived adaptive meshing.}
Finite-element accuracy depends strongly on how degrees of freedom are allocated~\citep{Ciarlet1978,Hughes2000,BrennerScott2008}. Classical mesh generators provide the machinery for constructing valid meshes from prescribed size or metric fields~\citep{Ruppert1995,Shewchuk1996,PerssonStrang2004,FreyGeorge2008,Gmsh}, including anisotropic metric formulations for directional solution features~\citep{LoseilleAlauzet2011,AlauzetLoseille2016}. The hard part is obtaining the target resolution. Adaptive FEM derives it from solved fields via residual, recovery, hierarchical, or goal-oriented error estimators~\citep{BabuskaRheinboldt1978,Kelly1983,BankWeiser1985,ZZ,ZZ1992SPR1,ZZ1992SPR2,AinsworthOden,Verfurth2013,ChamoinLegoll2023,BeckerRannacher2001}, with marking theory supporting solve--estimate--refine loops~\citep{Dorfler1996,MorinNochettoSiebert2002}. We use solver-derived adaptive data as offline expert supervision and learn to predict the corresponding sizing representation directly from CAD geometry and boundary conditions.

\paragraph{Learning adaptive sizing fields.}
Learning-based methods amortize the construction of adaptive meshes through learned refinement rules. Prior work learns densities, size functions, metrics, initial meshes, or local refinement policies from expert data or mesh graphs~\citep{MeshingNet,FidkowskiChen2021,Ojha2022,YangAMR2023,ASMR,GMRNet,GraphMesh}. Predicted refinement representations are often defined on a fixed grid, geometric parameterization, or existing mesh state. AMBER predicts resolution fields on successively generated meshes and iteratively invokes a mesh generator~\citep{AMBER}. LAMG conditions generation on sparse or coarse solution estimates~\citep{LAMG}. Neighboring work moves existing mesh nodes~\citep{HuangRussell1999,HuangRussell2010,GAdaptivity,UM2N} or learns mesh-based simulators and neural operators~\citep{MeshGraphNets,MAgNet,GeoFNO,Transolver,GINO}. \method{} jointly predicts sizing-point locations and values from CAD geometry and boundary conditions, providing a finite background sizing field for a standard mesh generator.

\paragraph{Continuous neural field representations.}
Implicit neural representations show that spatial signals can be modeled as continuous functions of coordinates, with positional encodings or sinusoidal activations improving high-frequency detail~\citep{NeRF,FourierFeatures,SIREN}. In scientific machine learning, physics-informed neural networks and neural operators use related ideas to learn PDE solutions or solution operators~\citep{PINN,DeepONet,FNO,GeoFNO,GINO}. GAOT combines geometry-aware graph-operator components with a Transformer processor to approximate PDE solution operators on irregular domains~\citep{GAOT}. We use its spatial processor and physical decoder within a mesh-generation model. The shared spatial representation supports sizing-point prediction, with an FEM-supervised response branch conditioning sizing features through FiLM.

\paragraph{Adaptive sampling for continuous fields.}
Continuous field representations require finite evaluation locations. PINNs enforce losses on finite collocation points, and their performance can vary substantially with the sampling strategy~\citep{Daw2022PINNSampling,Wu2023PINNSampling}. Adaptive collocation methods therefore add, resample, or redistribute points using residual, failure-probability, or node-generation criteria to better cover localized residuals, sharp gradients, or moving fronts~\citep{Gao2023FIPINN,Peng2022RANG}. NeRF represents a continuous radiance field and uses hierarchical sampling to concentrate evaluations along rays~\citep{NeRF}. In \method{}, sizing-point coordinates parameterize the finite background field consumed by the mesh generator. Differentiable field reconstruction couples their locations and values under a fixed point budget.

%% file: sec/3_method.tex
\section{Method}\label{sec:method}
\begin{figure}[!t]
    \centering
    \includegraphics[width=\columnwidth]{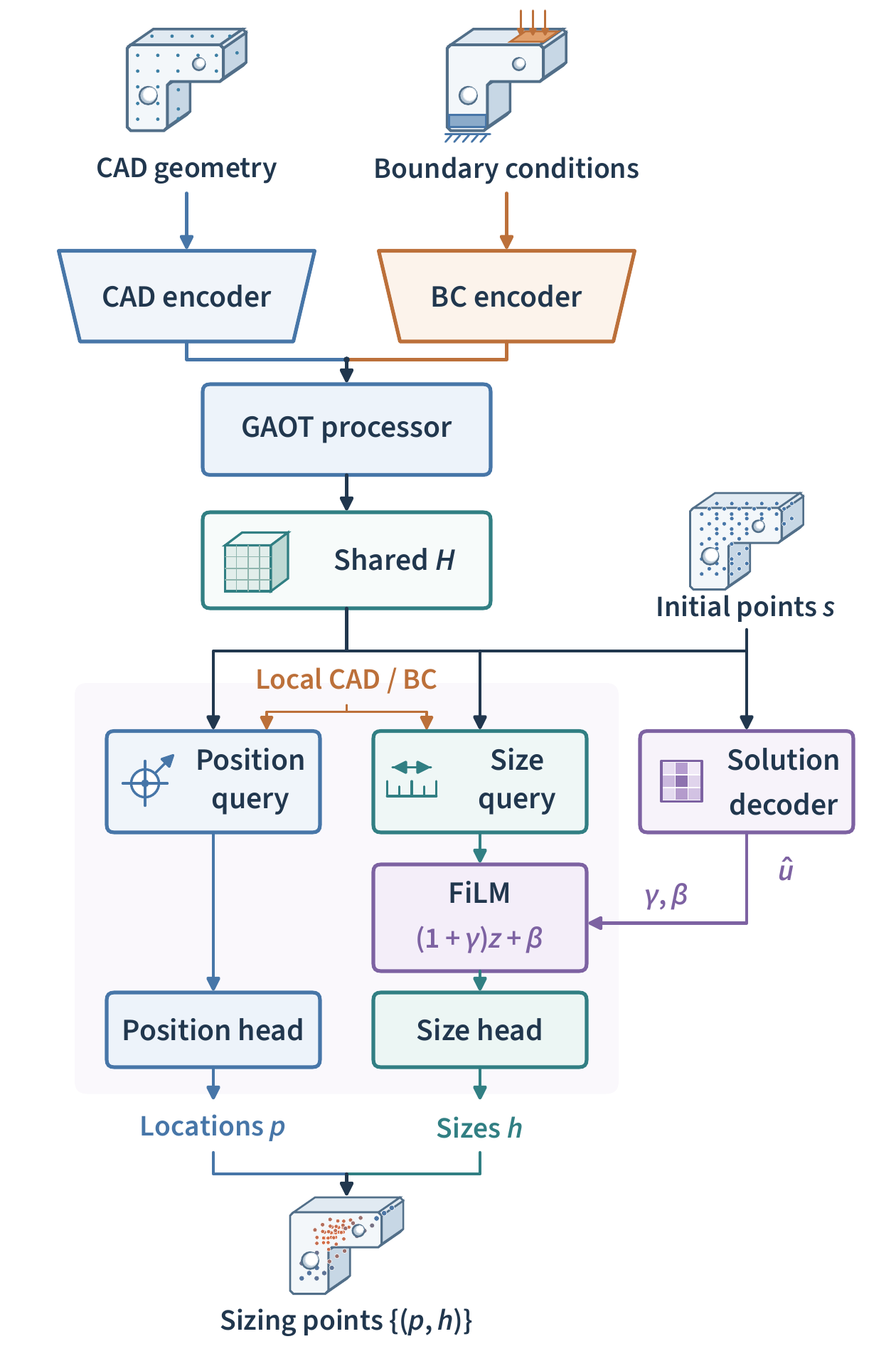}
    \caption{\textbf{\method{} architecture.} The CAD/BC encoders and GAOT processor construct the shared feature field $H$. Initial points $s$ query $H$ and local conditions to predict locations $p_i$ and sizes $h_i$. The solution decoder predicts response $\hat u$, whose FiLM scale increments $\gamma$ and shifts $\beta$ modulate sizing features $z$.}
    \label{fig:method}
\end{figure}

\subsection{Problem Formulation}\label{sec:method:setup}
Given a CAD domain $\Omega\subset\mathbb{R}^3$ and boundary conditions $B$, adaptive mesh generation allocates a finite element budget to the spatial resolution required by the physical problem. We represent this allocation with sizing points, each carrying a desired local element size. From an initial point set $S=\{s_i\}_{i=1}^{N}\subset\Omega$ sampled using CAD geometry, \method{} predicts
\begin{equation}
\mathcal{P}_\theta=F_\theta(\Omega,B,S)
=\{(p_i,h_i)\}_{i=1}^{N},
\label{eq:joint-field}
\end{equation}
$N$ is the fixed number of initial and predicted points, and $i$ indexes paired point slots. $F_\theta$ is the neural predictor with trainable parameters $\theta$, and $\mathcal P_\theta$ is its output point set. Each $p_i\in\Omega$ is a learned location and $h_i>0$ is its target local element size. The point locations allocate the spatial representation, and their values specify the requested mesh resolution. A conventional mesh generator constructs the final mesh from this finite sizing representation.

As shown in Figure~\ref{fig:method}, a geometry- and boundary-conditioned spatial representation supports private position and sizing queries. An FEM-supervised solution decoder supplies physical-response conditioning to sizing prediction. Differentiable field reconstruction couples point placement and sizing during training. At inference, a single neural forward pass produces the sizing points, followed by global size calibration and mesh generation.

\subsection{Geometry and Boundary Conditioning}\label{sec:method:conditioning}
We sample a shared table of CAD surface locations, normals, and prescribed boundary attributes. Sampling allocates coverage to each CAD face and each physical BC region, including small loaded or prescribed-temperature patches. The geometry view contains position--normal tokens $\mathcal C=\{[\tilde b_j,n_j]\}$ from the full table. Index $j$ identifies sampled surface rows, $\tilde b_j\in\mathbb R^3$ is a normalized surface location, and $n_j\in\mathbb R^3$ is its outward unit normal. The BC view selects the physical boundary rows and forms $\mathcal B=\{[\tilde b_j,t_j,n_j,v_j]\}$, where $t_j$ is the boundary-role label and $v_j$ contains the prescribed physical value. Square brackets concatenate the listed attributes. Coordinates are normalized using the CAD bounding box, with physical scale retained in positional embeddings.

At each node $r$ of a regular spatial lattice $\mathcal R$, separate encoders aggregate local CAD neighbors and attend to the physical BC tokens. Their features initialize a shared spatial field,
\begin{equation}
\begin{aligned}
H_0(r)&=\operatorname{Fuse}\bigl(E_C(r,\mathcal C),E_B(r,\mathcal B)\bigr),\\
H&=\operatorname{GAOTProc}(H_0).
\end{aligned}
\label{eq:shared-field}
\end{equation}
$E_C$ and $E_B$ are the learned CAD and BC feature aggregators evaluated at $r$. $\operatorname{Fuse}$ concatenates their outputs and applies a learned linear projection to obtain the initial feature $H_0(r)$. The native GAOT processor~\cite{GAOT}, denoted $\operatorname{GAOTProc}$, maps the lattice features $H_0$ to the shared field $H$. Boundary aggregation accounts for the sampling measure of each physical face. This representation brings geometry and boundary conditions into a common spatial context that is read by all three prediction branches.

\subsection{Learned Sizing-Point Placement}\label{sec:method:placement}
The position branch allocates the finite sizing representation through a single coordinate update. For each initial point $s_i$, its query combines a positional embedding with trilinearly sampled $H(s_i)$. It reads separate local CAD and BC neighborhoods and cross-attends to the shared field. A normalized hidden feature then predicts a displacement,
\begin{equation}
\begin{aligned}
z_i^p&=Q_p(s_i,H,\mathcal C,\mathcal B),\\
p_i&=\mathcal A_\Omega\bigl(s_i+D_p(z_i^p)\bigr).
\end{aligned}
\label{eq:point-placement}
\end{equation}
$Q_p$ is the position-query module and $z_i^p$ is its hidden feature vector at $s_i$. Superscript $p$ labels the placement branch. $D_p$ maps this feature to a three-component displacement using non-affine layer normalization followed by a linear head. The CAD-derived map $\mathcal A_\Omega$ uses a bounded coordinate transform and regional reflection to place proposals in certified interior regions. It handles nonconvex boundaries and holes while providing piecewise-differentiable point coordinates. During training, the reconstruction objective in Section~\ref{sec:method:training} determines how these locations should adapt to the target sizing field.

\subsection{Solution-Aware Sizing Prediction}\label{sec:method:sizing}
The sizing branch uses its own query parameters to read local CAD/BC conditions and the shared field at the initial points. The native GAOT solution decoder predicts the corresponding physical response,
\begin{equation}
\begin{aligned}
z_i^h&=Q_h(s_i,H,\mathcal C,\mathcal B),\\
\hat u_i&=D_u(H,s_i).
\end{aligned}
\label{eq:sizing-queries}
\end{equation}
$Q_h$ is the sizing-query module, $z_i^h$ is its hidden feature vector, and superscript $h$ labels the sizing branch. $D_u$ is the physical-response decoder, and $\hat u_i$ is its prediction at $s_i$. The response is scalar temperature for heat conduction and a three-component displacement vector for elasticity. An affine map converts the predicted response into channel-wise FiLM parameters~\cite{FiLM},
\begin{equation}
\begin{aligned}
(\gamma_i,\beta_i)&=A_u\bigl(\operatorname{sg}(\hat u_i)\bigr),\\
\tilde z_i^h&=(1+\gamma_i)\odot z_i^h+\beta_i,
\end{aligned}
\label{eq:solution-film}
\end{equation}
$A_u$ is the learned affine parameter generator. Its outputs $\gamma_i$ and $\beta_i$ are scale increments and additive shifts with the same channel count as $z_i^h$. The resulting feature is $\tilde z_i^h$, $\odot$ denotes element-wise multiplication, and $1$ is the all-ones vector. The stop-gradient operator $\operatorname{sg}$ forwards its argument's value and blocks derivatives through it. The sizing head produces bounded log sizes,
\begin{equation}
\begin{aligned}
a_i&=a_{\min}+(a_{\max}-a_{\min})\,
\sigma\bigl(D_h(\tilde z_i^h)\bigr),\\
h_i&=\exp(a_i),
\end{aligned}
\label{eq:size-head}
\end{equation}
$D_h$ maps the modulated feature to a scalar logit, $\sigma$ is the logistic sigmoid, and $a_i=\log h_i$ is the predicted natural log size. The prescribed lower and upper size limits are $h_{\min}$ and $h_{\max}$, with log bounds $a_{\min}=\log h_{\min}$ and $a_{\max}=\log h_{\max}$. Both queries evaluate features at $s_i$, and the output slot pairs the predicted size $h_i$ with the moved location $p_i$. The resulting pair jointly specifies where the sizing field is represented and the target resolution there.

\subsection{Differentiable Field Reconstruction}\label{sec:method:training}
Offline expert data provide sizing supervision, and FEM solutions supply physical-response targets. For each positive-volume expert tetrahedron $K$, let $h_K^*$ denote its recorded target element size. A supervision coordinate $q\in K$ receives the target fields
\begin{equation}
\begin{aligned}
h^*(q)&=h_K^*,\\
a^*(q)&=\log h^*(q).
\end{aligned}
\label{eq:expert-sizing}
\end{equation}
$h^*$ is the target sizing field, $a^*$ is its natural logarithm, and superscript $*$ denotes an offline target. We reconstruct log size at the independently sampled coordinate $q$,
\begin{equation}
\begin{aligned}
\hat a_\theta(q)&=\sum_{i=1}^{N}w_i(q)a_i,\\
w_i(q)&=\frac{\exp\bigl(-\|q-p_i\|_2^2/(2\sigma_R^2)\bigr)}
{\sum_{k=1}^{N}\exp\bigl(-\|q-p_k\|_2^2/(2\sigma_R^2)\bigr)}.
\end{aligned}
\label{eq:field-reconstruction}
\end{equation}
$\hat a_\theta(q)$ is the reconstructed log size, and $w_i(q)$ is the normalized Gaussian weight of sizing point $i$ at $q$. Indices $i$ and $k$ range over the $N$ predicted sizing points, and $\|\cdot\|_2$ is the Euclidean norm. The reconstruction-kernel width $\sigma_R$ is fixed from the initial point spacing. Each update samples $N_q$ supervision coordinates by choosing positive-volume expert tetrahedra with equal probability and sampling uniformly within each selected element. This measure distributes supervision across expert elements, giving refined regions representation in the training objective.

The sizing loss compares the reconstructed field with the expert field,
\begin{equation}
\mathcal L_{\mathrm{size}}=
\frac{1}{N_q\sigma_a^2}\sum_{m=1}^{N_q}
\bigl[\hat a_\theta(q_m)-a^*(q_m)\bigr]^2,
\label{eq:reconstruction-loss}
\end{equation}
$\mathcal L_{\mathrm{size}}$ is the normalized sizing-reconstruction error, $q_m$ is the $m$-th of the $N_q$ sampled supervision coordinates, and $\sigma_a$ is the training-set standard deviation of target log sizes. The reconstruction weights depend on $p_i$, and the reconstructed values depend on $a_i$. Consequently, the same field objective trains both point placement and sizing. Both gradient paths also update the shared spatial representation.

The solution decoder receives FEM-response targets at valid initial points. Let $\hat U$ collect the predictions $\hat u_i$ at these points and let $U^*$ collect their paired FEM targets. An overbar denotes applying the task's physical normalization to either collection. The complete objective is
\begin{equation}
\begin{aligned}
\mathcal L_u&=\operatorname{MSE}(\bar{\hat U},\bar U^*),\\
\mathcal L&=\mathcal L_{\mathrm{size}}+0.1\,\mathcal L_u.
\end{aligned}
\label{eq:training-objective}
\end{equation}
$\mathcal L_u$ is the auxiliary physical-response loss, $\mathcal L$ is the total training objective, and $0.1$ is the relative weight of physical supervision. $\operatorname{MSE}$ denotes mean squared error over valid points and response components. Temperature normalization uses the prescribed temperature span and a training-set response scale. Elasticity uses the known load factor and a training-set unit-load response scale. The FEM-response objective trains the physical decoder, while sizing gradients pass through the FiLM parameters and the sizing-feature pathway.

\input{tables/matched_budget_results}

\begin{figure*}[!t]
\centering
\includegraphics[width=\textwidth]{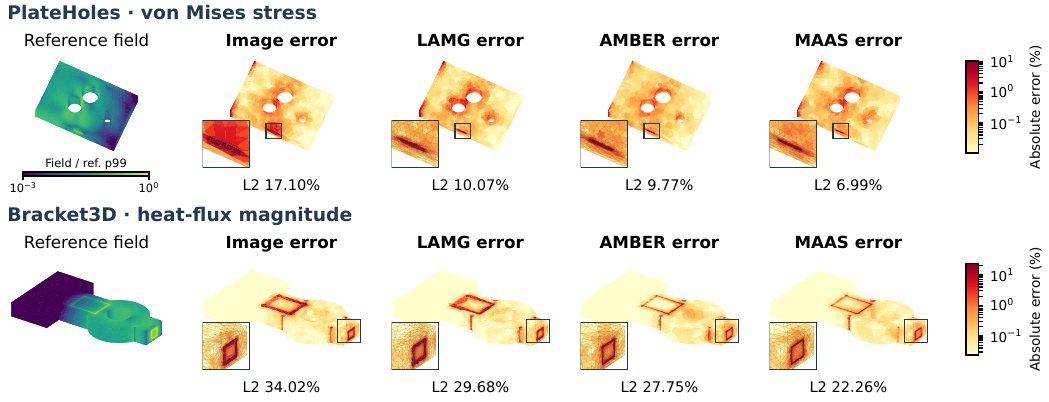}
\caption{Matched-budget final-FEM scalar errors for Image, LAMG, AMBER, and \method{}. Left, refined reference fields. Colors show nodal absolute errors as a percentage of the reference-field 99th percentile, with IDW transfer. Each row shares the view, logarithmic error scale, and reference-selected inset.}
\label{fig:mesh_comparison}
\end{figure*}

\subsection{Solver-Free Mesh Generation}\label{sec:method:infer}
For a new CAD and BC specification, \method{} prepares the shared boundary table and geometry-derived initial points, then predicts $\mathcal P_\theta$ in one forward pass. Gmsh~\cite{Gmsh} receives the predicted locations and scalar target sizes through a sparse scalar-point (SP) background field stored in POS/PostView format. The Gaussian log-field reconstruction supplies the training objective, and the SP reader supplies the deployed sizing field.

Given a target count $N_{\mathrm{tar}}$ of tetrahedral elements, a global multiplicative coefficient $\alpha>0$ calibrates the sizing scale,
\begin{equation}
\tilde h_i=\operatorname{clip}(\alpha h_i,h_{\min},h_{\max}).
\label{eq:budget-calibration}
\end{equation}
$\tilde h_i$ is the calibrated size attached to $p_i$, and $\operatorname{clip}$ clamps its first argument to the interval $[h_{\min},h_{\max}]$. Calibration adjusts $\alpha$ through trial mesh constructions until the element count matches the target within the prescribed tolerance. The final mesh is
\begin{equation}
\hat M=G\bigl(\Omega,\{(p_i,\tilde h_i)\}_{i=1}^{N}\bigr).
\label{eq:mesh-generation}
\end{equation}
$G$ denotes the mesh-generation procedure implemented with Gmsh, and $\hat M$ is its output tetrahedral mesh. The mesh generator constructs connectivity and enforces geometric constraints. Physical conditioning is supplied by the response predicted within the neural network. Online generation cost includes input preparation, the neural forward pass, sizing-field export, budget-calibration trials, and final mesh construction.

%% file: tables/matched_budget_results.tex
\begin{table}[!t]
\centering
\caption{Matched-budget results over 60 test CADs per family (\%). $E$, disp, and vm denote reference-energy, displacement-magnitude, and von-Mises errors. Temp and flux denote temperature and heat-flux-magnitude errors.}
\label{tab:matched_budget_results}
\footnotesize
\setlength{\tabcolsep}{2pt}
\setlength{\aboverulesep}{0.25pt}
\setlength{\belowrulesep}{0.25pt}
\renewcommand{\arraystretch}{0.98}
\begin{tabular}{@{}p{0.75in}@{\hspace{6pt}}p{0.43in}@{\hspace{4pt}}p{\dimexpr\columnwidth-0.75in-0.43in-10pt\relax}@{}}
\toprule
\rowcolor[gray]{0.93}\multicolumn{3}{c}{\emph{Elasticity}}\\
\midrule
Scenario & Method & \begin{tabular*}{\linewidth}{@{\extracolsep{\fill}}rrrr@{}}ZZ$\downarrow$ & $E\downarrow$ & disp$\downarrow$ & vm$\downarrow$\end{tabular*} \\
\midrule
\multirow{7}{*}{PlateHoles} & \textit{Expert} & \begin{tabular*}{\linewidth}{@{\extracolsep{\fill}}rrrr@{}}5.203 & 0.606 & 0.495 & 7.784\end{tabular*} \\
 & \textbf{\method{}} & \begin{tabular*}{\linewidth}{@{\extracolsep{\fill}}rrrr@{}}\textbf{5.577} & \textbf{0.700} & \textbf{0.574} & \textbf{7.690}\end{tabular*} \\
 & AMBER & \begin{tabular*}{\linewidth}{@{\extracolsep{\fill}}rrrr@{}}6.366 & 0.850 & 0.654 & 8.937\end{tabular*} \\
 & LAMG & \begin{tabular*}{\linewidth}{@{\extracolsep{\fill}}rrrr@{}}7.258 & 1.238 & 1.065 & 9.762\end{tabular*} \\
 & Image & \begin{tabular*}{\linewidth}{@{\extracolsep{\fill}}rrrr@{}}15.697 & 4.109 & 0.681 & 19.981\end{tabular*} \\
 & Uniform & \begin{tabular*}{\linewidth}{@{\extracolsep{\fill}}rrrr@{}}14.052 & 3.430 & 1.234 & 19.772\end{tabular*} \\
 & Curv. & \begin{tabular*}{\linewidth}{@{\extracolsep{\fill}}rrrr@{}}15.529 & 3.918 & 0.632 & 19.619\end{tabular*} \\
\midrule
\multirow{7}{*}{CurvedBracket} & \textit{Expert} & \begin{tabular*}{\linewidth}{@{\extracolsep{\fill}}rrrr@{}}5.348 & 2.772 & 4.069 & 14.435\end{tabular*} \\
 & \textbf{\method{}} & \begin{tabular*}{\linewidth}{@{\extracolsep{\fill}}rrrr@{}}\textbf{5.930} & 3.006 & 4.099 & \textbf{14.940}\end{tabular*} \\
 & AMBER & \begin{tabular*}{\linewidth}{@{\extracolsep{\fill}}rrrr@{}}8.227 & 5.552 & 7.582 & 16.879\end{tabular*} \\
 & LAMG & \begin{tabular*}{\linewidth}{@{\extracolsep{\fill}}rrrr@{}}9.982 & 3.706 & 4.181 & 20.324\end{tabular*} \\
 & Image & \begin{tabular*}{\linewidth}{@{\extracolsep{\fill}}rrrr@{}}8.728 & 3.383 & 4.099 & 20.444\end{tabular*} \\
 & Uniform & \begin{tabular*}{\linewidth}{@{\extracolsep{\fill}}rrrr@{}}10.954 & 4.250 & 5.057 & 21.571\end{tabular*} \\
 & Curv. & \begin{tabular*}{\linewidth}{@{\extracolsep{\fill}}rrrr@{}}11.733 & \textbf{2.026} & \textbf{2.021} & 17.759\end{tabular*} \\
\midrule
\multirow{7}{*}{Mold3D} & \textit{Expert} & \begin{tabular*}{\linewidth}{@{\extracolsep{\fill}}rrrr@{}}3.996 & 1.687 & 1.676 & 5.721\end{tabular*} \\
 & \textbf{\method{}} & \begin{tabular*}{\linewidth}{@{\extracolsep{\fill}}rrrr@{}}\textbf{4.012} & \textbf{1.137} & \textbf{1.262} & \textbf{5.497}\end{tabular*} \\
 & AMBER & \begin{tabular*}{\linewidth}{@{\extracolsep{\fill}}rrrr@{}}5.530 & 1.676 & 1.746 & 6.208\end{tabular*} \\
 & LAMG & \begin{tabular*}{\linewidth}{@{\extracolsep{\fill}}rrrr@{}}5.219 & 2.045 & 4.124 & 7.218\end{tabular*} \\
 & Image & \begin{tabular*}{\linewidth}{@{\extracolsep{\fill}}rrrr@{}}7.111 & 2.943 & 3.798 & 8.913\end{tabular*} \\
 & Uniform & \begin{tabular*}{\linewidth}{@{\extracolsep{\fill}}rrrr@{}}10.302 & 5.868 & 5.713 & 11.988\end{tabular*} \\
 & Curv. & \begin{tabular*}{\linewidth}{@{\extracolsep{\fill}}rrrr@{}}7.523 & 1.597 & 1.647 & 7.938\end{tabular*} \\
\bottomrule
\end{tabular}
\par\vspace{3.5pt}
\begin{tabular}{@{}p{0.75in}@{\hspace{6pt}}p{0.43in}@{\hspace{4pt}}p{\dimexpr\columnwidth-0.75in-0.43in-10pt\relax}@{}}
\toprule
\rowcolor[gray]{0.93}\multicolumn{3}{c}{\emph{Heat conduction}}\\
\midrule
Scenario & Method & \begin{tabular*}{\linewidth}{@{\extracolsep{\fill}}rrr@{}}ZZ$\downarrow$ & temp$\downarrow$ & flux$\downarrow$\end{tabular*} \\
\midrule
\multirow{7}{*}{Bracket3D} & \textit{Expert} & \begin{tabular*}{\linewidth}{@{\extracolsep{\fill}}rrr@{}}6.782 & 0.098 & 4.210\end{tabular*} \\
 & \textbf{\method{}} & \begin{tabular*}{\linewidth}{@{\extracolsep{\fill}}rrr@{}}\textbf{7.113} & \textbf{0.110} & \textbf{4.317}\end{tabular*} \\
 & AMBER & \begin{tabular*}{\linewidth}{@{\extracolsep{\fill}}rrr@{}}8.230 & 0.143 & 5.378\end{tabular*} \\
 & LAMG & \begin{tabular*}{\linewidth}{@{\extracolsep{\fill}}rrr@{}}8.631 & 0.212 & 5.362\end{tabular*} \\
 & Image & \begin{tabular*}{\linewidth}{@{\extracolsep{\fill}}rrr@{}}10.968 & 0.479 & 7.541\end{tabular*} \\
 & Uniform & \begin{tabular*}{\linewidth}{@{\extracolsep{\fill}}rrr@{}}13.400 & 0.683 & 9.950\end{tabular*} \\
 & Curv. & \begin{tabular*}{\linewidth}{@{\extracolsep{\fill}}rrr@{}}15.378 & 0.968 & 11.864\end{tabular*} \\
\midrule
\multirow{7}{*}{FoldedConsole} & \textit{Expert} & \begin{tabular*}{\linewidth}{@{\extracolsep{\fill}}rrr@{}}5.697 & 0.062 & 2.775\end{tabular*} \\
 & \textbf{\method{}} & \begin{tabular*}{\linewidth}{@{\extracolsep{\fill}}rrr@{}}\textbf{6.235} & 0.078 & \textbf{3.391}\end{tabular*} \\
 & AMBER & \begin{tabular*}{\linewidth}{@{\extracolsep{\fill}}rrr@{}}6.640 & 0.078 & 4.240\end{tabular*} \\
 & LAMG & \begin{tabular*}{\linewidth}{@{\extracolsep{\fill}}rrr@{}}6.725 & \textbf{0.070} & 3.809\end{tabular*} \\
 & Image & \begin{tabular*}{\linewidth}{@{\extracolsep{\fill}}rrr@{}}8.443 & 0.089 & 5.750\end{tabular*} \\
 & Uniform & \begin{tabular*}{\linewidth}{@{\extracolsep{\fill}}rrr@{}}14.368 & 0.141 & 12.922\end{tabular*} \\
 & Curv. & \begin{tabular*}{\linewidth}{@{\extracolsep{\fill}}rrr@{}}13.948 & 0.295 & 11.579\end{tabular*} \\
\midrule
\multirow{7}{*}{PerfBeam} & \textit{Expert} & \begin{tabular*}{\linewidth}{@{\extracolsep{\fill}}rrr@{}}6.349 & 0.094 & 3.830\end{tabular*} \\
 & \textbf{\method{}} & \begin{tabular*}{\linewidth}{@{\extracolsep{\fill}}rrr@{}}\textbf{6.858} & 0.122 & \textbf{3.946}\end{tabular*} \\
 & AMBER & \begin{tabular*}{\linewidth}{@{\extracolsep{\fill}}rrr@{}}6.911 & \textbf{0.099} & 4.484\end{tabular*} \\
 & LAMG & \begin{tabular*}{\linewidth}{@{\extracolsep{\fill}}rrr@{}}8.348 & 0.193 & 4.961\end{tabular*} \\
 & Image & \begin{tabular*}{\linewidth}{@{\extracolsep{\fill}}rrr@{}}12.086 & 0.520 & 7.759\end{tabular*} \\
 & Uniform & \begin{tabular*}{\linewidth}{@{\extracolsep{\fill}}rrr@{}}13.106 & 0.581 & 8.784\end{tabular*} \\
 & Curv. & \begin{tabular*}{\linewidth}{@{\extracolsep{\fill}}rrr@{}}15.008 & 0.939 & 10.778\end{tabular*} \\
\bottomrule
\end{tabular}
\end{table}

%% file: sec/4_experiments.tex
\section{Experiments}
\label{sec:experiments}

\renewcommand{\topfraction}{0.95}
\renewcommand{\dbltopfraction}{0.95}
\renewcommand{\textfraction}{0.05}
\setcounter{topnumber}{4}
\setcounter{dbltopnumber}{4}
\setcounter{totalnumber}{6}
\setlength{\textfloatsep}{10pt plus 2pt minus 2pt}
\setlength{\floatsep}{8pt plus 2pt minus 2pt}
\setlength{\dbltextfloatsep}{12pt plus 2pt minus 2pt}
\setlength{\dblfloatsep}{8pt plus 2pt minus 2pt}
\setlength{\abovecaptionskip}{6pt}

\begin{figure}[!t]
\centering
\includegraphics[width=.82\columnwidth]{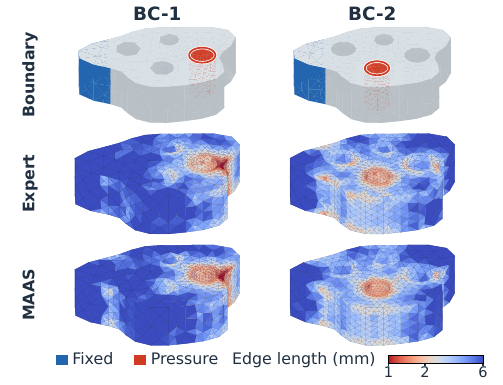}
\caption{Same geometry, different loading conditions. Blue marks the fixed surfaces and red marks the pressurized hole. Warmer colors indicate shorter surface edges.}
\label{fig:mold3d_bc}
\end{figure}

\subsection{Experimental Setup}
\label{sec:setup}
\paragraph{Tasks and data.}
The six families in Table~\ref{tab:matched_budget_results} each contain 420 training, 60 validation, and 60 test CADs.
Geometry-disjoint splits vary both geometry parameters and BCs, with one BC configuration per CAD.
Each family-specific model trains for 8400 updates with batch size four.
Five full validation evaluations select the lowest mean final-mesh ZZ estimate, followed by testing on all 360 held-out CADs.

\paragraph{Comparisons and budgets.}
We compare with Uniform, Curvature, a four-channel geometry-only Image model, coarse-solution-conditioned LAMG~\cite{LAMG}, and a volumetric AMBER adaptation~\cite{AMBER}.
The six-family AMBER baseline retains the initial coarse graph and coarse/fine connections, with interpolated-vertex supervision.
Every method matches the per-CAD Expert integer element target within $\pm3\%$.

\paragraph{Evaluation.}
Final-mesh ZZ estimates use fresh FEM solutions~\cite{ZZ}.
Independent-reference evaluation measures displacement-magnitude, stress, and energy errors for elasticity, and temperature and heat-flux-magnitude errors for heat conduction.
Thermal fields use C3D10 interpolation and physical gradients at 8192 common reference-volume queries per CAD.
The compositional study uses vector heat-flux error.
Additional implementation details, experimental results, and visualizations are provided in the supplementary material.

\subsection{Matched-Budget Mesh Quality}
\label{sec:results:main}
\paragraph{Consistent final-mesh gains.}
Matched element counts link lower final-FEM errors to a more useful allocation of resolution (Table~\ref{tab:matched_budget_results}).
\method{} achieves lower mean ZZ estimates than all five baselines on every family, with a 14.75\% aggregate reduction relative to AMBER.
The gain occurs on 312 of 360 test CADs, and every \method{} mesh meets the budget tolerance.
A CAD-paired bootstrap gives a 95\% interval of [13.68\%, 15.83\%] for the aggregate reduction.

\begin{figure*}[!t]
\centering
\includegraphics[width=\textwidth]{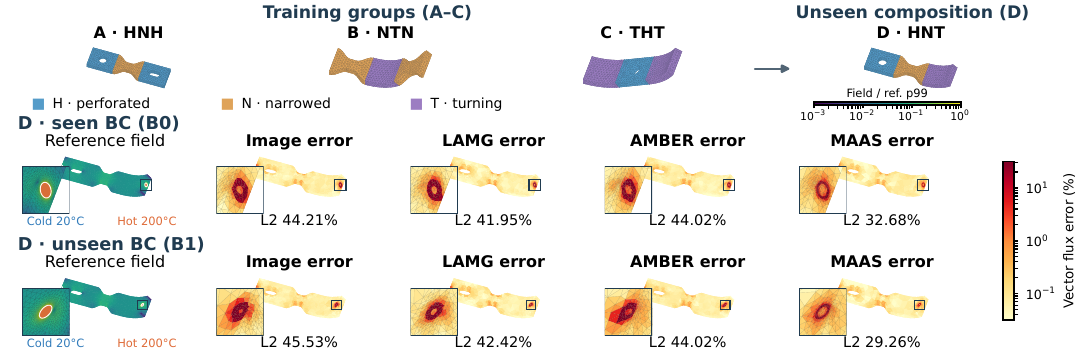}
\caption{Generalization to unseen compositions and BCs. Top, training groups A--C and held-out D. Bottom, one D CAD under two BC combinations, with refined-reference flux magnitude and four methods' final-FEM vector-flux errors with IDW transfer. Methods share the error scale and each row's hot-patch zoom. Blue/orange patches mark 20/200$^\circ$C.}
\label{fig:composition}
\end{figure*}

\paragraph{Physical accuracy.}
The allocation gains carry through to independent-reference FEM accuracy.
\method{} achieves the lowest stress error among competing methods on all three elastic families and lower heat-flux-magnitude errors than AMBER across all three thermal families.
Both quantities depend on solution derivatives, so their gains demonstrate improved resolution of mechanical and thermal field variation.

\paragraph{Spatial allocation.}
Figure~\ref{fig:mesh_comparison} shows that \method{} reduces high-error regions at the loaded edge and hot patch, where the solution changes rapidly. The insets link these gains to local mesh resolution.
In Figure~\ref{fig:mold3d_bc}, we move the pressure between two holes on the same Mold3D part, keeping the fixed surfaces and pressure magnitude unchanged. At matched element counts, Expert and \method{} refine the newly loaded hole and coarsen the previously loaded one.

\subsection{Generalization to Geometry and BC Compositions}
\label{sec:composition}
\input{tables/composition_results}
\paragraph{Compositional split.}
Three-section solids combine perforated (H), narrowed (N), and curved-turn (T) sections.
Source groups A/B/C each combine two types, covering all directed pairwise connections.
Held-out D combines all three, sharing component rules, parameter ranges, and material.
Each learned method trains on 840 source CADs and is selected on 120 source validation CADs.
Testing crosses 60 new source-group CADs and 60 D-group CADs with seen and held-out BC combinations, giving 240 conditions and four 60-condition cells (Table~\ref{tab:composition}).
G0/G1 denote new source-group/held-out-composition CADs, and B0/B1 denote seen/held-out BC combinations.
Target combinations are excluded from training, normalization fitting, and selection.

\paragraph{Transfer of refinement allocation.}
\method{} preserves Expert-level recovered accuracy when familiar components form a new overall structure.
The source-group and held-out-composition ZZ means stay close under seen BCs, demonstrating transfer across the new arrangement of perforations, narrow sections, and turns.
Changed BC combinations also produce a smaller mean ZZ increase for \method{} than for AMBER.
With geometry and BC combinations jointly held out, \method{} reduces ZZ, temperature, and vector heat-flux errors by 23.5\%, 33.6\%, and 27.4\% relative to LAMG, the strongest baseline in this cell.
\method{} has lower errors in all three metrics than each baseline across all 240 conditions.

Figure~\ref{fig:composition} shows the associated response on one held-out D-group CAD.
Changing its BC combination changes the reference heat-flow pattern around the active patches.
\method{} keeps the patch-interior errors lower in both conditions, with larger errors localized along the patch boundary.
This paired view links BC-dependent refinement to the resolution demand created on unchanged geometry.

\subsection{Online Generation Efficiency}
\label{sec:efficiency}
\begin{figure}[!t]
\centering
\includegraphics[width=\columnwidth]{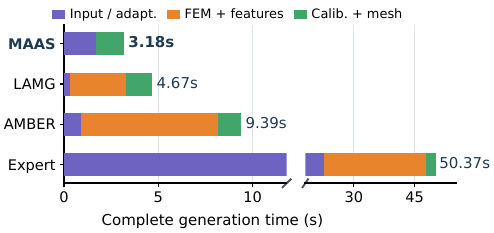}
\caption{Complete generation time on 18 CADs, three repeats, eight CPU threads. FEM includes feature/result processing. Learned-method calibration and Expert's terminal FEM/ZZ stopping check are included.}
\label{fig:online_cost}
\end{figure}

\method{} reduces complete generation time by 66.1\% relative to AMBER (Figure~\ref{fig:online_cost}).
Timing covers CAD/BC preparation, inference, field export, all budget calibration, final meshing, and method-required FEM on 18 budget-stratified CADs (three per family), with three repeats and resident A100 models at eight CPU threads.
The dominant saving comes from eliminating the online FEM and associated physical-feature processing that occupy the largest AMBER cost block.
\method{} replaces these solves and feature updates with one neural sizing prediction, followed by budget-calibrated mesh construction.
Expert accumulates both FEM and meshing costs through its repeated solve--refine cycles.

\subsection{Ablations and Sizing-Point Analysis}
\label{sec:ablation}
\begin{figure}[!t]
\centering
\includegraphics[width=\columnwidth]{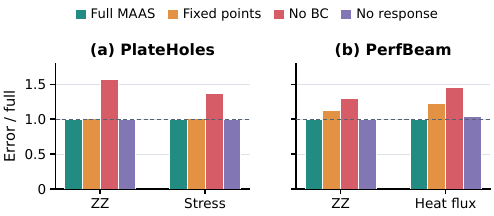}
\caption{Ablations on 60 test CADs per family, normalized to full \method{} ($1\times$). Stress and heat flux are errors in von Mises stress and flux magnitude from the final FEM solutions. Lower is better.}
\label{fig:ablation}
\end{figure}

Figure~\ref{fig:ablation} compares full \method{}, fixed points, constant BC inputs, and a variant that omits the auxiliary solution branch (No response) on PlateHoles and PerfBeam.
Each configuration shares the full training split, update budget, validation-selection rule, and 60 test CADs.

\paragraph{Boundary conditioning and point movement.}
\input{sec/ablation_findings}
The associated stress and heat-flux errors also increase.
BC inputs supply the physical context needed to distinguish refinement demand within a geometry family.
Learning point locations gives field reconstruction the spatial freedom to capture this demand at a fixed point count.
On PerfBeam, it reduces ZZ and heat-flux errors by 11.3\% and 18.8\% relative to fixed locations, under the same sizing-point and mesh-element budgets.

\paragraph{Physical conditioning.}
Supervised response conditioning reduces final-FEM temperature and heat-flux errors on PerfBeam by 4.1\% and 3.4\% relative to joint removal.
These independent-reference field gains accompany comparable ZZ levels.
The response branch supplies sizing features with a learned physical estimate, linking the auxiliary prediction to the accuracy of the downstream solve.

\begin{figure}[!t]
\centering
\includegraphics[width=\columnwidth]{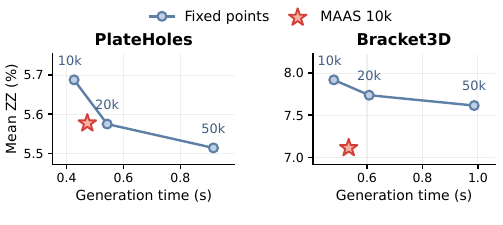}
\caption{Movable 10k MAAS points versus a fixed-density curve. ZZ averages 60 test CADs at matched element budgets. Time averages four interleaved repeats per CAD from prepared inputs to final meshes, with budget calibration recorded separately.}
\label{fig:point_counts}
\end{figure}

\paragraph{Representation efficiency.}
Figure~\ref{fig:point_counts} compares learned placement with increasing fixed-point density.
The sizing-point count controls the capacity and processing cost of the intermediate background field.
With fixed Gaussian bandwidth, moving a point changes where its sizing value influences reconstruction.
This gives the finite field spatial flexibility to represent refined patches together with their surrounding size transitions.
All configurations share training and final-mesh budgets, so the curves measure how efficiently this representation supports FEM accuracy.
At the same 10,000-point budget, learned placement lowers ZZ relative to fixed placement in both families. The fixed-density sweep then shows how much of this improvement can be recovered by adding points to a fixed layout.
On Bracket3D, 10,000 movable points outperform 50,000 fixed points in both ZZ and heat-flux error, with 45.9\% lower generation time.
On PlateHoles, 10,000 movable points match the ZZ of 20,000 fixed points. Increasing to 50,000 fixed points gives a small further reduction in ZZ at nearly twice the generation time of 10,000 movable points.
The flattening curves show why increasing the number of fixed points becomes an inefficient way to refine the sizing field. It adds samples throughout the part, including regions where the target size varies slowly.

Across three training seeds, ZZ variation is smaller than the change caused by fixing point locations in both families, supporting reproducible allocation gains.

%% file: tables/composition_results.tex
\begin{table}[!t]
\centering
\caption{Geometry and BC composition results over 60 conditions per cell (\%). Flux denotes vector heat-flux error.}
\label{\compositionTableLabel}
\footnotesize
\setlength{\tabcolsep}{2pt}
\renewcommand{\arraystretch}{1.02}
\setlength{\aboverulesep}{0.25pt}
\setlength{\belowrulesep}{0.25pt}
\begin{tabular*}{\columnwidth}{@{\extracolsep{\fill}}lrrrrrr@{}}
\toprule
\rowcolor[gray]{0.93}\multicolumn{7}{c}{\emph{New source-group CADs (G0)}}\\
\midrule
& \multicolumn{3}{c}{Seen BC (B0)} & \multicolumn{3}{c}{Held-out BC (B1)} \\
\cmidrule(lr){2-4}\cmidrule(l){5-7}
Method & ZZ$\downarrow$ & temp$\downarrow$ & flux$\downarrow$ & ZZ$\downarrow$ & temp$\downarrow$ & flux$\downarrow$ \\
\midrule
\textbf{\method{}} & \textbf{6.897} & \textbf{0.267} & \textbf{31.245} & \textbf{7.494} & \textbf{0.288} & \textbf{30.265} \\
AMBER & 9.037 & 0.446 & 42.305 & 10.180 & 0.560 & 42.382 \\
LAMG & 8.947 & 0.372 & 40.329 & 9.672 & 0.413 & 40.488 \\
Image & 9.676 & 0.454 & 44.276 & 11.146 & 0.557 & 45.901 \\
Uniform & 12.815 & 0.671 & 55.184 & 13.851 & 0.907 & 56.523 \\
Curvature & 12.013 & 1.155 & 62.201 & 13.953 & 1.386 & 63.060 \\
\bottomrule
\end{tabular*}
\par\vspace{3.5pt}
\begin{tabular*}{\columnwidth}{@{\extracolsep{\fill}}lrrrrrr@{}}
\toprule
\rowcolor[gray]{0.93}\multicolumn{7}{c}{\emph{Held-out geometry compositions (G1)}}\\
\midrule
& \multicolumn{3}{c}{Seen BC (B0)} & \multicolumn{3}{c}{Held-out BC (B1)} \\
\cmidrule(lr){2-4}\cmidrule(l){5-7}
Method & ZZ$\downarrow$ & temp$\downarrow$ & flux$\downarrow$ & ZZ$\downarrow$ & temp$\downarrow$ & flux$\downarrow$ \\
\midrule
\textbf{\method{}} & \textbf{6.950} & \textbf{0.261} & \textbf{30.929} & \textbf{7.568} & \textbf{0.288} & \textbf{29.925} \\
AMBER & 9.080 & 0.449 & 42.556 & 10.330 & 0.584 & 42.677 \\
LAMG & 9.131 & 0.394 & 41.286 & 9.898 & 0.433 & 41.222 \\
Image & 9.773 & 0.455 & 44.338 & 11.294 & 0.549 & 46.137 \\
Uniform & 12.918 & 0.688 & 55.687 & 13.921 & 0.956 & 57.366 \\
Curvature & 12.398 & 1.300 & 64.752 & 14.378 & 1.519 & 65.465 \\
\bottomrule
\end{tabular*}
\end{table}

%% file: sec/ablation_findings.tex
Removing explicit BC inputs increases ZZ error by 56.8\% on PlateHoles and 30.2\% on PerfBeam.

%% file: sec/5_conclusion.tex
\section{Conclusion}
\method{} learns both refinement demand and its spatial allocation by jointly predicting sizing-point locations and values from CAD geometry and boundary conditions.
This finite sizing representation drives conventional volume mesh generation without online PDE solves.
Across six three-dimensional elasticity and heat-conduction families, \method{} lowers mean final-mesh ZZ by 14.75\% relative to AMBER and complete online generation time by 66.1\%, including budget calibration.
Geometry and BC composition tests demonstrate zero-shot transfer to unseen combinations.

%% file: sec/llm_usage.tex
\section*{LLM Usage Statement}
We used OpenAI's ChatGPT to assist with implementing research code, polishing the manuscript for clarity and readability, identifying relevant publications for the related work discussion, and preparing figures.

%% file: supplement.tex
\twocolumn[%
  \centering
  {\Large\bfseries Supplementary Material\par}
  \vspace{16pt}
]
\raggedbottom
\appendix
\setcounter{figure}{0}
\setcounter{table}{0}
\setcounter{equation}{0}
\renewcommand{\theHfigure}{supp.\arabic{figure}}
\renewcommand{\theHtable}{supp.\arabic{table}}
\renewcommand{\theHequation}{supp.\arabic{equation}}
\renewcommand{\compositionTableLabel}{tab:supp:composition}
\renewcommand{\thefigure}{S\arabic{figure}}
\renewcommand{\thetable}{S\arabic{table}}
\renewcommand{\theequation}{S\arabic{equation}}

\section{Implementation Details}
\label{sec:supp:implementation}
\begin{table}[t]
\centering
\small
\caption{Configuration of the three-dimensional \method{} model.}
\label{tab:implementation}
\begin{tabular}{@{}p{0.49\columnwidth}p{0.44\columnwidth}@{}}
\toprule
Component & Setting \\
\midrule
Shared CAD/BC surface table & 4096 points \\
Initial sizing points & 10,000 points \\
Shared spatial lattice & $16^3$ nodes, width 48 \\
GAOT patch size & $2^3$ nodes \\
Transformer processor & 3 layers, width 256, 8 heads \\
Private queries & Width 256, 4 heads \\
Local CAD/BC neighborhoods & 16 neighbors per type \\
Position updates & One \\
Gaussian width & $0.5\times$ median initial nearest-neighbor spacing \\
Sizing supervision per update & 1024 queries per CAD \\
Physical-loss weight & 0.1 \\
Target size range & $[0.5,15.0]$ mm \\
\bottomrule
\end{tabular}
\end{table}

\subsection{CAD and Boundary-Condition Inputs}
Each CAD face receives at least eight surface samples, and each physical BC face receives at least 24. The remaining sampling budget is allocated by face area. CAD tokens use the full table, and BC tokens select its physical rows, including prescribed zero-valued conditions. For a physical face indexed by $f$, let $n_f$ be its sample count and $A_f$ its area. Heat-conduction attention uses the per-sample measure $24/n_f$. Elasticity uses $A_f/n_f$ and includes the face area in the shared-field BC embedding. Fixed and loaded roles are read separately with shared attention parameters, then averaged.

For elastic training, each prescribed BC configuration has eight resampled boundary-point views. Resampling refreshes the BC-face rows and their matching CAD coordinates. Validation and testing use a fixed view. The shared-field load payload is scaled by a known pressure-times-loaded-area factor relative to a training-set reference. The predicted displacement is restored with this factor and a training-set unit-response scale before FiLM. Physical MSE uses unit-load normalization. Private position and sizing queries read the original ten-channel BC tokens. Temperature targets use the prescribed cold value and span with training-set scaling.

\subsection{Point Prediction and Field Reconstruction}
The coordinate head uses non-affine layer normalization and a linear three-component displacement prediction. CAD preprocessing constructs certified interior regions. A bounded coordinate transform followed by regional reflection maps the predicted coordinates into these regions. The Gaussian reconstruction width is fixed from the median nearest-neighbor spacing of the initial points. Deployment exports 10,000 scalar SP records at the predicted locations through a POS/PostView background field. Gmsh reads these scalar sizes while constructing C3D10 tetrahedral meshes. Boundary extension, curvature-based sizing, and point-based sizing are disabled in the mesher configuration.

\paragraph{Queries and outputs.}
The position branch, size branch, and physical decoder query the shared spatial field at the same initial points $s_i$.
The position branch produces $p_i$, while the sizing branch assigns $h_i$ to the corresponding output slot.
The final representation consists of the pairs $(p_i,h_i)$.
Keeping the query coordinates fixed lets both private branches use the same CAD and BC neighborhoods during their single forward pass.
Learning $p_i$ controls where the resulting sizing value influences the reconstructed field.

\paragraph{Gradient paths.}
The Gaussian sizing loss updates both the predicted log sizes and their locations through the reconstruction weights.
Both paths also update the shared spatial field.
The predicted physical response is detached before FiLM, so the response decoder is trained by its auxiliary FEM loss.
The shared field receives gradients from both the sizing and physical objectives.
This distinguishes response-conditioned sizing from optimization of the physical decoder through the sizing loss.

\paragraph{Training and deployment fields.}
Training evaluates a differentiable Gaussian reconstruction of the predicted log sizes.
At deployment, each predicted point and its positive scalar size are written as an SP record, and the Gmsh PostView reader extends these values to mesh-generation queries.
The two readers use the same predicted point--value pairs.
Gaussian width controls the training reconstruction, while PostView and the mesher's gradation rules determine the realized size transitions in the final tetrahedral mesh.

\subsection{Training and Mesh Construction}
Each family is trained from a cold initialization for 8400 Adam updates with batch size four and seed 20261001. The learning rate is $10^{-4}$ for 7875 updates, followed by a 525-update cosine schedule from $5\times10^{-5}$ to $5\times10^{-6}$. Every update samples 1024 supervision coordinates per CAD by uniformly selecting positive-volume Expert tetrahedra and then uniformly sampling barycentric coordinates. Each selected tetrahedron supplies its recorded Expert sizing value as the target at the sampled coordinate. All normalization statistics are fitted on the training split. Full 60-case validation runs occur every 1680 updates, and the lowest mean final-mesh ZZ error selects the checkpoint, with earlier updates selected on ties. Global size calibration matches each integer element target within $\pm3\%$ and clips scaled sizes to $[0.5,15.0]$ mm.

\section{Experimental Setup}
\label{sec:supp:setup}

\subsection{Six-Family Benchmark}
Each family in Table~\ref{tab:families_supp} uses 420 training, 60 validation, and 60 test CADs. Geometry parameters and prescribed boundary conditions vary across CADs. All splits are geometry-disjoint, and each CAD has one prescribed BC configuration. Models are trained separately for each family. The shared-4096 model has 10,000 initial sizing points, one learned position update, Gaussian log-size reconstruction, and auxiliary physical-loss weight 0.1 throughout the six-family study. Volumetric heat sources and body forces are explicitly zero.

\begin{table}[t]
\centering
\small
\caption{Three-dimensional benchmark families. Every family uses 420/60/60 training/validation/test CADs.}
\label{tab:families_supp}
\footnotesize
\setlength{\tabcolsep}{3pt}
\begin{tabular}{@{}p{.25\columnwidth}p{.33\columnwidth}p{.34\columnwidth}@{}}
\toprule
Family & Geometry variation & BC menu \\
\midrule
PlateHoles & Hole number, radii, centers & Three load faces and moving patches \\
CurvedBracket & Centerline, sections, lug hole & Five support--load templates \\
Mold3D & Outline, ports, thickness & Five support--load templates \\
Bracket3D & Neck, lug, slot, mounting holes & Ten ordered cold--hot pairs \\
PerfBeam & Holes, dimensions, waist & Cold--hot pairs on four regions \\
FoldedConsole & Fold, flanges, cutouts & Five cold--hot pairs \\
\bottomrule
\end{tabular}
\end{table}

\input{sec/benchmark_details}

\subsection{Baseline Configurations}
\input{sec/baseline_details}

\subsection{Reference and Field Transfer}
\label{sec:supp:reference}
Every final mesh is solved with quadratic tetrahedral FEM. Elastic ZZ estimates use CalculiX DAT integration-point stresses and linear superconvergent patch recovery. Thermal ZZ estimates use the shared heat-flux recovery implementation. The refined reference uses the same CAD, material, and BCs, with Expert sizes multiplied by 0.4 and clipped to $[0.2,8.0]$\,mm. The reference is a separate refined FEM solution.

Elastic reference fields are transferred to the nodes of each evaluated mesh using its 12 nearest reference nodes and inverse squared distance weights. The discrete relative field error is
\begin{equation}
\varepsilon_f = 100\frac{\lVert f_m-f_{r\rightarrow m}\rVert_2}{\lVert f_{r\rightarrow m}\rVert_2}.
\end{equation}
Here $\varepsilon_f$ is the percentage error, $f_m$ is the evaluated-mesh nodal field, and $f_{r\rightarrow m}$ is the refined-reference field transferred to those nodes. The operator $\lVert\cdot\rVert_2$ denotes the discrete Euclidean norm over evaluated nodes and, for a vector field, its components. Elastic displacement uses scalar magnitude and stress uses the von Mises scalar. The composition study uses this nodal transfer for temperature and three-component heat flux. Per-case errors are averaged with equal weight over each 60-case test set.

The reference-energy error is
\begin{equation}
\varepsilon_{\mathcal E}=100\frac{|\mathcal E_m-\mathcal E_r|}{|\mathcal E_r|}.
\end{equation}
Here $\mathcal E_m$ and $\mathcal E_r$ are the scalar strain energies from the evaluated and refined-reference solves, respectively, and $\varepsilon_{\mathcal E}$ is their relative difference in percent. These energies use the CalculiX DAT output.

\subsection{Thermal Evaluation at Common Volume Positions}
\label{sec:supp:thermal_reference}
The three thermal families use 8192 shared reference-volume queries per CAD. Reference tetrahedra are sampled according to their corner volumes, followed by uniform barycentric sampling and quadratic geometric mapping. Quadratic-Jacobian importance weights account for curved elements. Every method's temperature and physical gradient are evaluated using its C3D10 shape functions at the same positions. Heat flux is
\begin{equation}
\mathbf q_m(\mathbf x)=-k\nabla T_m(\mathbf x).
\end{equation}
Here $\mathbf x$ is a spatial position, $T_m$ is the final-mesh FEM temperature, $\nabla T_m$ is its physical spatial gradient, $k=45$ is the common isotropic conductivity in the dataset units, and $\mathbf q_m$ is the heat-flux vector. Subscript $m$ identifies the evaluated mesh. Reference quantities use subscript $r$ and the same definition.

The common valid set contains queries located inside every compared mesh. Field errors use
\begin{equation}
\varepsilon_f^{V}=100\sqrt{\frac{\sum_{j\in\mathcal I}w_j\|f_m(\mathbf x_j)-f_r(\mathbf x_j)\|_2^2}{\sum_{j\in\mathcal I}w_j\|f_r(\mathbf x_j)\|_2^2}}.
\end{equation}
Here $\varepsilon_f^{V}$ is the volume-weighted percentage error, $j$ indexes shared query positions $\mathbf x_j$, $\mathcal I$ is their common valid index set, and $w_j$ is the ratio of the absolute quadratic geometric Jacobian determinant to the sampled tetrahedron's corner volume. The field $f$ denotes temperature $T$, flux magnitude $\|\mathbf q\|_2$, or flux vector $\mathbf q$. The norm is scalar absolute value or Euclidean vector norm as appropriate. Common-volume coverage is the sum of $w_j$ on $\mathcal I$ divided by the sum over all requested queries. Each CAD receives equal weight in the reported family mean.

\input{sec/extended_evaluation}

\section{Generalization}
\label{sec:supp:generalization}

\subsection{Geometry Grammar and Boundary-Condition Split}
The geometry grammar contains perforated (H), narrowed (N), and curved-turn (T) sections. Group A combines H and N, group B combines N and T, and group C combines T and H. Each source CAD has three sections with both permitted types present. Group D contains one section of each type. The source groups cover the directed pairwise transitions used in D, with common section interfaces and continuous parameter ranges. The representative geometries in the main paper visualize one ordering per group.

Each source group contributes 280 training and 40 validation CADs, for 840/120 source CADs in total. The source MAAS model receives 16,800 updates with batch size four and is selected by five full source validation evaluations. The final selected checkpoint is at update 16,800. The thermal conductivity is 45 in the declared material units, and the prescribed cold and hot temperatures are 20 and 200 degrees Celsius. The BC conditions use actual physical patches on the CAD.

Evaluation uses 60 new source-group CADs, 20 per group, and 60 D-group CADs, ten for each ordering of H/N/T. Each CAD is evaluated under a seen BC combination and a held-out combination. This gives G0B0, G0B1, G1B0, and G1B1, each with 60 conditions. G0/G1 indicate source-group/new-composition geometry, and B0/B1 indicate seen/held-out BC combinations. One integer element target derived from the CAD's seen-BC Expert mesh is shared across BC conditions and methods. Target CADs and the held-out BC combination do not enter normalization fitting, training, or checkpoint selection.

\subsection{Errors Under Separate and Joint Changes}
\input{tables/composition_results}
\input{tables/paired_composition}
With seen BCs, the mean ZZ of \method{} remains close between G0B0 and G1B0.
Changing the BC combination causes a larger increase in recovered error in both geometry groups.
The source components can therefore retain their learned refinement behavior after recombination, while the choice of physical terminals changes how much resolution those components require.
Table~\ref{tab:supp:composition} gives the absolute errors of all six methods.
The paired reductions quantify the gains over LAMG on the same CADs and element targets.

We draw 10,000 paired bootstrap resamples within each 60-CAD cell.
For aggregate intervals, resampling preserves the two geometry groups and retains both BC conditions of each selected CAD.

\begin{figure*}[t]
\centering
\includegraphics[width=\textwidth]{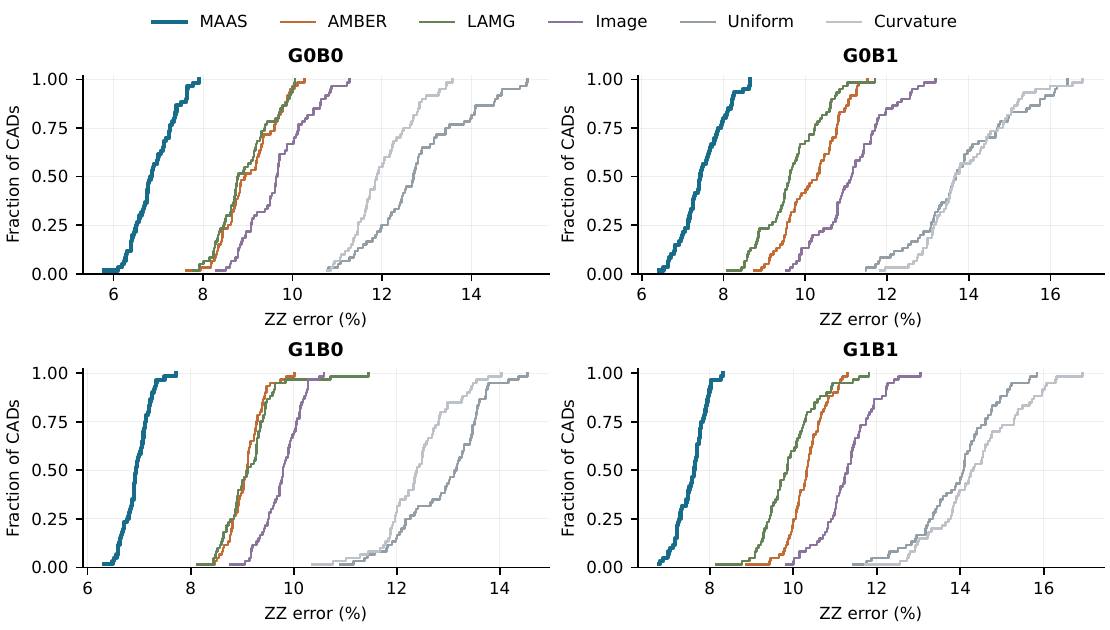}
\caption{Empirical cumulative distributions of final-mesh ZZ errors for all six methods in the four composition cells. Each curve contains 60 test conditions. G0/G1 distinguish new source-group CADs and held-out geometry compositions. B0/B1 distinguish seen and held-out BC combinations.}
\label{fig:supp:composition_distributions}
\end{figure*}

In the composition study, the empirical distributions show the six methods separately for every geometry/BC cell.
The G0B0-to-G1B0 comparison changes the structural composition with seen boundary pairings, and G0B0-to-G0B1 changes the boundary pairing on new source-group CADs.
The joint G1B1 cell combines these changes.
All 240 conditions have lower MAAS ZZ, temperature, and vector-flux errors than the corresponding five baseline predictions.
Resampling both BC conditions together preserves the fixed-CAD control when reporting aggregate uncertainty.

\subsection{Expert Comparison in the Composition Study}
MAAS achieves lower vector heat-flux errors than the same-budget Expert meshes in both G0B0 and G1B0, at 31.245\% and 30.929\% compared with 32.991\% and 32.989\%. Its ZZ means are 6.897\% and 6.950\%, compared with Expert's 6.856\% and 6.881\%, giving relative differences of 0.59\% and 1.00\%. Both comparisons use the same fixed per-CAD budget protocol and refined reference. The held-out BC's native Expert mesh has its own adaptation budget and is reported separately from the shared-budget method comparison.

\FloatBarrier

\section{Computational Efficiency}
\label{sec:supp:efficiency}
\subsection{Complete Generation Time}
\begin{figure}[t]
\centering
\includegraphics[width=\columnwidth]{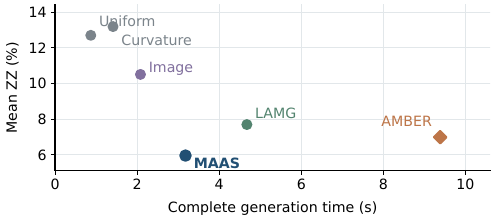}
\caption{Final-mesh quality and complete online latency. Quality averages 360 test CADs. Timing uses 18 budget-stratified CADs with three repeats, eight CPU threads, and resident A100 models, including calibration and method-required online FEM.}
\label{fig:supp:online_cost}
\end{figure}

The online generation clock starts from CAD and boundary conditions and includes input preparation, network inference, sizing-field export, all budget-calibration attempts, and final mesh construction. Method-required online FEM solves are included. Quality-evaluation solves have a separate clock. Model initialization and warm-up are recorded separately from the resident-model timing.

\begin{table}[t]
\centering
\footnotesize
\setlength{\tabcolsep}{3pt}
\caption{Complete online generation times (s), averaged over 18 CADs and three repeats. Stage columns use eight threads. Input covers preparation/adaptation. FEM+feat. includes online FEM and associated graph/interpolation work. Calib./mesh includes field export, all budget calibration, and final meshing. Expert uses the original AMR stopping checks and all-round meshing. Its one-thread entry is unmeasured. 1T/8T give total times under one/eight CPU threads.}
\label{tab:cost_supp}
\input{tables/online_cost_results}
\end{table}

The eight-thread solver and feature-construction stage takes 7.285\,s for AMBER and 2.936\,s for LAMG. AMBER records online FEM together with physical-graph construction, while LAMG records its coarse solve together with interpolation. Input/adaptation covers preparation, prediction, adaptation, and the remaining orchestration. Calibration, field export, and final meshing take 1.501\,s for MAAS and 1.213\,s for AMBER. The three stages partition the continuous wall clock of each execution.

Expert is measured on the same 18 CADs with three repeats and eight threads, taking 50.367\,s on average. Its original per-CAD round limit, ZZ threshold, and size bounds are retained. The timing includes every adaptive round and the final FEM/ZZ check used by the stopping rule. Expert adaptation includes ZZ recovery and sizing updates. Its FEM stage includes result processing, and its meshing stage includes every AMR mesh construction. Native AMR remeshing produces element counts between 0.451 and 1.065 times the saved Expert counts.

The one-thread totals are 3.613\,s for MAAS and 10.061\,s for AMBER.
LAMG takes 5.318\,s with one thread and 4.675\,s with eight, including its coarse physical input.
Image, Uniform, and Curvature provide additional reference points with their own input and meshing costs.
Together with the matched-budget quality tables, these measurements describe the accuracy--cost choices offered by the compared methods.
The fixed-density comparison in Section~\ref{sec:supp:fixed_density} measures generation from prepared inputs through a final mesh. The movable-point-count comparison in Section~\ref{sec:supp:point_count} additionally reports pure neural-forward time.

\subsection{Prescribed Final-Mesh Budgets}
On 60 test CADs each from PlateHoles and Bracket3D, we apply the same 5,000, 10,000, and 20,000 tetrahedron targets to every CAD with frozen models.
All six methods attain the prescribed counts within 3\%.
At each budget in both families, \method{} has lower mean ZZ and independent-reference stress or heat-flux error than AMBER.
At 10,000 elements, the respective physical errors for \method{} and AMBER are 8.04\% and 9.11\% on PlateHoles and 4.76\% and 5.63\% on Bracket3D.
Complete generation at this budget averages 4.18\,s and 12.94\,s on PlateHoles and 3.60\,s and 11.10\,s on Bracket3D, over three budget-stratified CADs per family with three repeats and one CPU thread.
Across the six family--budget settings, \method{} averages 3.0--7.0 mesh builds, including calibration and the final build.

\begin{figure*}[t]
\centering
\includegraphics[width=\textwidth]{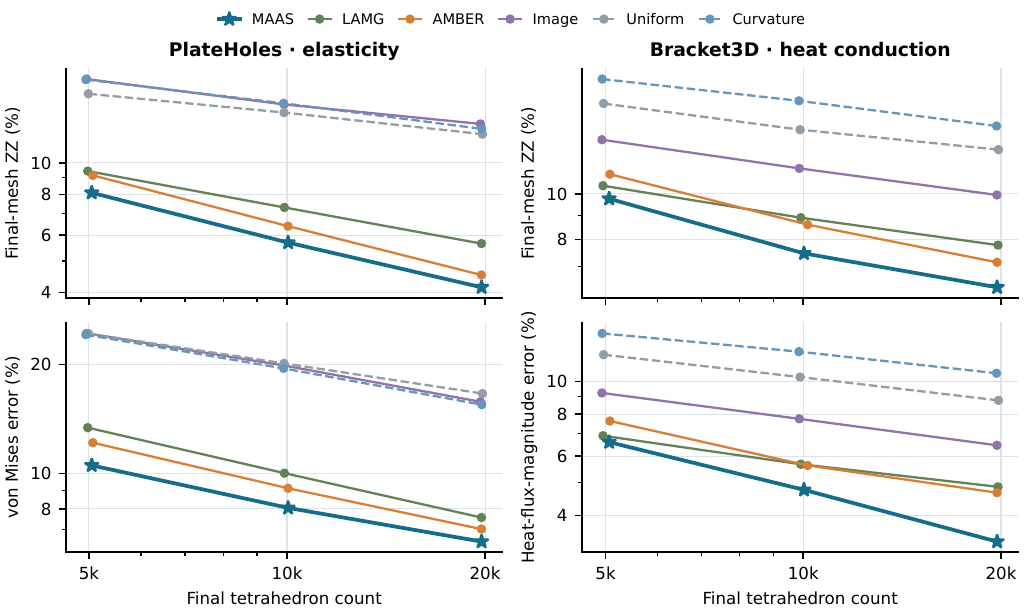}
\caption{Final-mesh accuracy at prescribed tetrahedron counts. Each marker averages 60 test CADs per family. All methods meet the same 5k, 10k, and 20k targets within 3\%. Bottom panels show reference-field errors in von Mises stress and heat-flux magnitude.}
\label{fig:supp:final_budget_quality}
\end{figure*}

Figure~\ref{fig:supp:final_budget_quality} shows how the recovered and independent-reference errors change with final tetrahedron count.
At all three budgets, \method{} has lower mean ZZ and physical-field error than each compared baseline in these two families.
The curves preserve this ordering as the final meshes become finer, so the gain extends beyond the per-CAD Expert targets used in the main table.

\begin{figure*}[t]
\centering
\includegraphics[width=\textwidth]{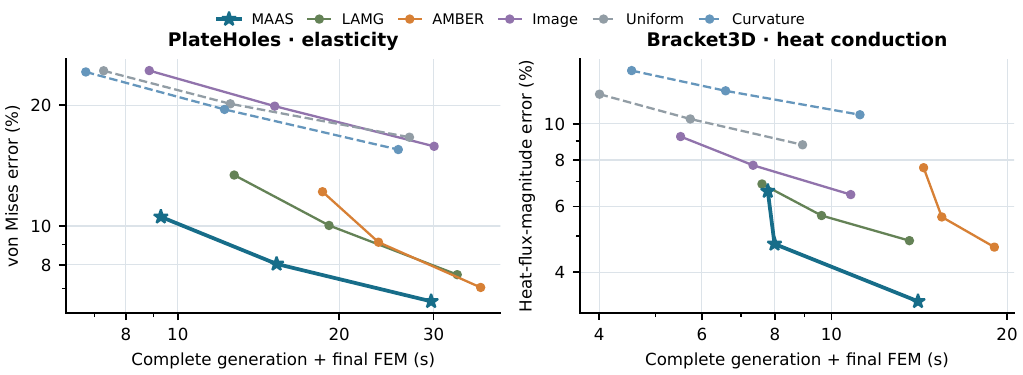}
\caption{Physical error versus time through generation and the final FEM solve at the three prescribed mesh budgets. Errors average 60 CADs; times average three budget-stratified CADs and three repeats with one CPU thread. The horizontal axis includes complete generation and the subsequent final-mesh FEM solve and result processing.}
\label{fig:supp:final_budget_cost}
\end{figure*}

The clock in Figure~\ref{fig:supp:final_budget_cost} extends through solving on the delivered mesh.
Larger targets increase both the cost of meshing and the cost of that final solve.
For \method{}, increasing the target is handled by rescaling one predicted field, followed by budget matching and mesh construction.
The lower errors across the quality curves and the full-task timing curves show how allocating resolution affects both mesh generation and the downstream FEM workload.

\FloatBarrier

\section{Ablations and Representation Analysis}
\label{sec:supp:ablations}
\subsection{Component Comparisons}
\input{tables/ablation_results}
\input{tables/thermal_control_results}
Thermal control fields use the common-volume C3D10 protocol of Section~\ref{sec:supp:thermal_reference}. Each study uses the intersection of its compared meshes. Table~\ref{tab:supp:thermal_controls} reports temperature, flux magnitude, and flux vector together with ZZ for the compared configurations.
The matched-training comparisons use PlateHoles elasticity and PerfBeam heat conduction. Table~\ref{tab:supp:ablation} gives absolute errors for the four configurations in the main-paper ablation figure. No response keeps the CAD and BC inputs, sets the response-supervision weight to zero, and bypasses the decoder and its FiLM conditioning of the sizing head. No BC provides a fixed 32-row table with zero coordinates, normals, and values, two constant role labels, and constant boundary measures. The known elastic load-restoration factor is set to one in this configuration. Fixed points uses the initial CAD points as output positions. Section~\ref{sec:supp:physical_paths} evaluates supervision and conditioning separately.

PlateHoles and PerfBeam each use 420/60/60 CADs. Every study model trains for 8400 updates with batch size four and 80 presentations per CAD. The component comparisons share initialization, CAD batches, supervision-query sequences, and training normalization. Point-count comparisons use nested prefixes of 3000, 5000, and 10,000 CAD seeds, with the declared Gaussian-width rule and 1024 equal-Expert-element supervision queries per CAD per update. Each model is selected by five full 60-CAD validation evaluations at updates 1680, 3360, 5040, 6720, and 8400. The selected model then evaluates all 60 test CADs at their shared element targets. Training repeats use seeds 20261001, 20261002, and 20261003. Each repeat contributes its mean over the same test CADs to the cross-seed mean and sample standard deviation.
Removing BC inputs raises both recovered error and the independent-reference field errors in the two families.
The geometry identifies the available features, while the BCs specify which load or thermal path acts through them.
At the same point count, learned movement helps the finite representation capture the resulting local size changes.

\subsection{Physical Supervision and Response Conditioning}
\label{sec:supp:physical_paths}
Physical-response conditioning improves the accuracy of the final FEM fields (Table~\ref{tab:supp:ablation}).
On PerfBeam, the full model reduces heat-flux-magnitude error from 4.084\% without the response branch to 3.946\%, together with lower temperature and vector heat-flux errors.
On PlateHoles, it also improves displacement and reference-energy accuracy.

The independent controls in Table~\ref{tab:supp:physical_path_factorial} connect the thermal-field improvement to both physical supervision and response conditioning.
Removing only the auxiliary FEM loss raises PerfBeam's heat-flux error to 4.141\%; removing only FiLM raises it to 3.998\%.
Learning the physical response and using it to guide sizing both contribute to the final mesh's heat-flux accuracy.
All four configurations share initialization, data, CAD batches, supervision-query sequences, training budget, and validation selection.
\input{tables/physical_path_factorial_results}
\input{tables/physical_prediction_diagnostics}

Auxiliary FEM supervision teaches the decoder to predict the response associated with the input geometry and boundary conditions.
FiLM transfers this predicted response to the sizing features, making local size assignments depend on the learned physical state.
Table~\ref{tab:supp:physical_diagnostics} shows the complementary roles: supervision improves response prediction, and FiLM makes that response affect sizing.
This supplies solution-aware guidance within the network's single forward pass, without an online FEM solve.

\subsection{Variation Across Training Seeds}
\label{sec:supp:training_seeds}
\input{tables/seed_stability_results}
\input{tables/seed_physical_results}
We repeat \method{}, AMBER, LAMG, and Image with three independently initialized models on each of the six families, yielding 72 trained models and 4320 test results.
\method{} and AMBER use seeds 20261001, 20261002, and 20261003; LAMG uses 20260722, 20261002, and 20261003; Image uses 20260713, 20261002, and 20261003.
Each method retains its data, normalization, optimization budget, and validation-selection protocol.
Every selected model is evaluated on the same 60 test CADs per family with matched element budgets.
We first average over these CADs, then report the mean and sample standard deviation across the three training repeats.
Thermal errors use the common-volume protocol of Section~\ref{sec:supp:thermal_reference}, with the same valid positions across all twelve method--seed combinations for each CAD.

\method{} has the lowest mean ZZ in all six families (Table~\ref{tab:supp:seed_stability}).
Its final-FEM stress and heat-flux errors are also lower than those of all three baselines in every corresponding family (Table~\ref{tab:supp:seed_physical}).
The advantage therefore persists across independent training runs in both recovered error and the accuracy of the final physical fields.
The ZZ sample standard deviations are 0.010 percentage points on PlateHoles and 0.003 on PerfBeam, compared with main-model fixed-location increases of 0.111 and 0.870 percentage points.
Across the physical metrics, von-Mises error is $7.662\pm0.042\%$ on PlateHoles and flux error is $3.959\pm0.080\%$ on PerfBeam.
These repeats show that the measured point-movement effects on the two families exceed the observed seed-to-seed ZZ variation.
The CAD-paired intervals in Section~\ref{sec:supp:paired} describe variation over test geometries for fixed trained models, while Tables~\ref{tab:supp:seed_stability} and~\ref{tab:supp:seed_physical} describe variation across training repeats.

\subsection{Locations, Sizes, and Realized Meshes}
\label{sec:supp:point_realization}
\begin{figure*}[t]
\centering
\includegraphics[width=\textwidth]{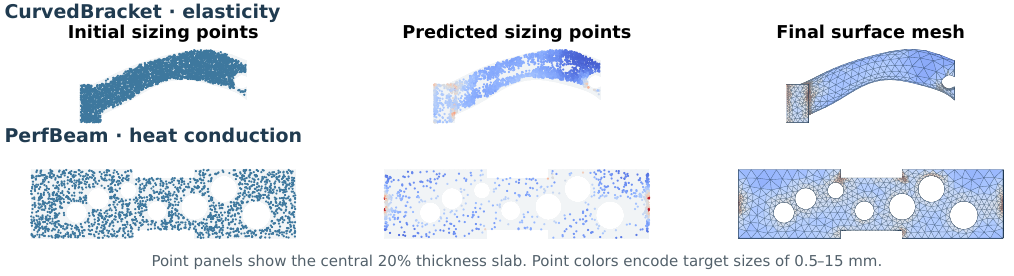}
\caption{Sizing-point realization on held-out CurvedBracket and PerfBeam CADs. The first two columns show the central 20\% thickness slab of the saved initial and predicted 10,000-point sets. Predicted-point colors encode target element sizes in millimeters. The final surface mesh is shown in the same planar view.}
\label{fig:sizing_points}
\end{figure*}

Figure~\ref{fig:sizing_points} connects the intermediate sizing representation to the final mesh.
The initial and predicted point sets use the same slice, so their spatial distributions can be compared directly.
Point colors show predicted sizes, while the adjacent surface mesh shows the resolution realized by the mesher.
The point distribution and its assigned values jointly determine where fine regions and their transitions can be represented.

\subsection{Movable Points and Fixed-Density Scaling}
\label{sec:supp:fixed_density}
\input{tables/fixed_density_results}
The fixed-density study uses PlateHoles elasticity and Bracket3D heat conduction.
Each family compares the frozen 10,000-point MAAS model with separately trained fixed-location models at 10,000, 20,000, and 50,000 points.
Every model receives 8400 updates with batch size four, corresponding to 80 exposures per training CAD, and is selected using five full 60-CAD validation evaluations of final-FEM ZZ.
All test meshes match the same per-CAD Expert element target within 3\%.
The fixed point sets share their original 10,000-point prefix, with the 20,000-point set nested in the 50,000-point set.
Gaussian bandwidth follows the same initial-spacing rule at each density, and all points use physical labels from the real Expert solution.

Generation time starts from preprocessed CPU CAD/BC tokens, initial points, neighbor arrays, and legal-domain arrays.
It includes input packing and transfer, the full conditional network forward pass, sparse SP export, and one final C3D10 mesh.
Each of the 60 test CADs is timed four times under a cyclic interleaved configuration order on the same GPU with eight CPU threads.
This produces 240 measurements per configuration and 1920 in total.
Budget calibration is measured separately, and the main paper's online-efficiency study specifies the complete fresh-CAD timing protocol.

\newpage
On Bracket3D, 10,000 movable points yield lower ZZ and heat-flux errors than 50,000 fixed points, with 45.9\% lower generation time.
On PlateHoles, they match the ZZ of 20,000 fixed points.
The 50,000-point fixed layout gives a small further reduction in ZZ and stress error at nearly twice the generation time of 10,000 movable points.
Learned placement therefore offers a different accuracy--cost tradeoff from increasing density globally, with the benefit depending on the geometry and physical problem.

\FloatBarrier
\subsection{Movable-Point Count Sensitivity}
\label{sec:supp:point_count}
\begin{figure}[t]
\centering
\includegraphics[width=\columnwidth]{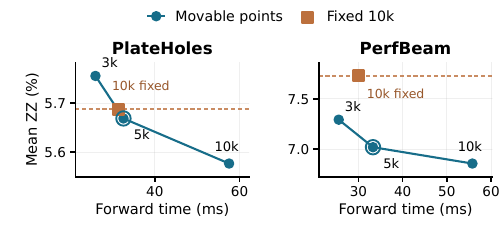}
\caption{Movable-point count sensitivity on PlateHoles and PerfBeam. Labels give point counts, and the dashed line marks fixed-10k ZZ. All models share training and final-mesh budgets. Forward times use three common CADs and three repeats.}
\label{fig:supp:support_capacity}
\end{figure}
All point-count models share training updates, supervision-query count, and final-mesh budgets.
Table~\ref{tab:supp:point_count} gives the complete errors and neural-forward times.
\input{tables/support_count_results}

With 5000 moved points, both families obtain lower ZZ and physical-field errors than fixed-10,000, with a slightly higher forward cost.
On PerfBeam, the 3000-point model improves both errors and forward time over fixed-10,000.
Increasing the movable point count improves ZZ and heat-flux accuracy at greater forward cost (Figure~\ref{fig:supp:support_capacity}).

On PlateHoles, increasing point count trades lower ZZ for higher stress error, with checkpoints selected by validation ZZ.
Equal-count comparisons isolate placement, while the point-count sweep additionally changes representation capacity.
The main model uses 10,000 points in all six families.

%% file: sec/benchmark_details.tex
\paragraph{Geometry and split construction.}
Each family contains 540 independently generated CADs, divided into 420 training, 60 validation, and 60 test geometries.
Each CAD receives one physical BC configuration.
Geometric validity checks maintain connected solids and admissible clearances between holes and external surfaces.
Shape parameters and BC choices vary within each split, and the family-specific models use the corresponding source training data for normalization and learning.
The separate composition study explicitly pairs BCs on the same test geometry.

\paragraph{PlateHoles elasticity.}
The domain is a $120\times80\times25$\,mm plate containing two to four cylindrical through-holes.
Hole radii range from 6 to 14\,mm, and centers vary subject to clearance constraints.
The end face at $x=0$ is fixed.
A localized 1\,MPa pressure patch is sampled on the opposite end face or either lateral face, with its center varying within that face.
The nominal patch fractions are selected from $\{0.06,0.09,0.12,0.18,0.24\}$.
For this family, the fraction scales each in-plane side length of the patch.
Hole configurations and pressure locations jointly change the load path and the stress concentrations that determine refinement demand.

\paragraph{CurvedBracket elasticity.}
Seven elliptical sections form a curved solid with randomized centerline, section radii, and terminal orientation.
Length ranges from 108 to 136\,mm, and the terminal lug contains a through-hole with radius from 4.5 to 7.0\,mm.
The five BC templates fix the root cap and load the lug-hole wall, fix the root cap and load the terminal cap, fix paired upper/lower root pads and load the lug-hole wall, or fix the root cap and load the upper or lower curved patch.
Pressure magnitudes range from 0.85 to 1.15\,MPa.
One template is assigned to each independent CAD, balanced across the family.
These configurations vary the stress path through the bend and around the terminal hole.

\paragraph{Mold3D elasticity.}
This family extrudes a smoothly perturbed planar outline containing four through-ports, denoted A--D.
Length, width, and thickness range over $[86,108]$, $[64,82]$, and $[14,22]$\,mm.
The ports vary in radius and location with the outline.
The five fixed-to-loaded region pairs are left side to port C, bottom to top, port A to right side, lower side to port B, and left side to port D.
The loaded region receives 1\,MPa pressure.
Each geometry receives one balanced template.
The combination of ports, the irregular perimeter, and changing supports yields distinct local and global stress paths.

All three elastic families use isotropic linear elasticity with Young's modulus 210\,GPa and Poisson's ratio 0.3.
Final evaluation uses quadratic tetrahedral FEM with stresses read from integration-point output.

\paragraph{Bracket3D heat conduction.}
The solid joins a perforated base to a terminal lug through a slotted neck.
Base dimensions, thickness, neck width, slot dimensions, mounting holes, and lug-hole radius vary.
Thickness ranges from 10 to 18\,mm and neck width from 22\,mm to a geometry-dependent maximum of 38\,mm.
The ten cold--hot templates use both directions of five region pairs, left base/right pad, left base/top, left base/bottom, right pad/top, and right pad/bottom.
One ordered pair is sampled per CAD.
The prescribed temperatures occupy localized physical patches with nominal patch fraction 0.12 and region-dependent minimum dimensions.
The narrow neck, slot, and chosen terminals control the conductive bottlenecks.

\paragraph{FoldedConsole heat conduction.}
Thin-walled consoles vary in segment lengths, wall dimensions, fold angle and radius, flange configuration, holes, notches, and end cutouts.
The five ordered cold--hot pairs are left end/right end, right end/left end, bottom edge/top flange, top flange/bottom edge, and left end/top flange.
The templates rotate across independently generated geometries.
Temperature conditions attach to the actual physical CAD faces.
The curved fold and cutouts redirect heat flow, while the terminal choice controls the active conduction path.

\paragraph{PerfBeam heat conduction.}
The perforated beam has length $[150,195]$\,mm, width $[36,58]$\,mm, and thickness $[10,20]$\,mm.
Four to seven through-holes vary in radius and position along the beam, and a variable waist can narrow its central region.
One ordered cold--hot pair is sampled from the left end, right end, top face, and bottom face.
Physical patches use nominal fraction 0.16 together with region-dependent minimum dimensions.
Hole spacing, the waist, and the selected terminals determine both long-range coupling and localized thermal gradients.

All thermal families use steady conduction with conductivity $45\,\mathrm{W\,m^{-1}K^{-1}}$, cold temperature $20\,^{\circ}\mathrm{C}$, and hot temperature $200\,^{\circ}\mathrm{C}$.
The remaining exterior boundary is adiabatic.
Patch dimensions are specified in each CAD's physical coordinates and used by both the FEM boundary assignment and the BC input construction.

\paragraph{Expert sizing and independent references.}
Offline ZZ-driven adaptive meshes supply the per-element sizing targets and the test element budgets.
The final neural field and each baseline are calibrated to the same per-CAD target within $\pm3\%$.
Independent refined solves use the same CAD, material, and BC specification with the finer sizing protocol defined in Section~\ref{sec:supp:reference}.
Each evaluated final mesh receives a fresh FEM solve before computing its recovered error and reference-field metrics.

%% file: sec/baseline_details.tex
All learned baselines use the declared geometry-disjoint training and validation splits and Expert sizing supervision.
Their mesh-construction procedures differ in the physical information they evaluate online.
AMBER uses the evolving mesh and its solved response, LAMG uses one coarse response, and Image uses a voxelized geometric representation.
Uniform and Curvature provide geometric references under the same final element budgets.

\begin{table}[t]
\centering
\footnotesize
\setlength{\tabcolsep}{2pt}
\caption{Learned-baseline training budgets. LR and WD denote the initial learning rate and weight decay. AMBER uses 128 updates per epoch.}
\label{tab:supp:baseline_training}
\begin{tabular*}{\columnwidth}{@{\extracolsep{\fill}}llrrr@{}}
\toprule
Method & Architecture & Epochs & LR & WD \\
\midrule
AMBER & Width 64, 20 blocks & 100 & $10^{-3}$ & $10^{-6}$ \\
LAMG & Width 16, 2 MP layers & 300 & $10^{-3}$ & $10^{-4}$ \\
Image & $48^3$, base width 16 & 200 & $10^{-3}$ & $10^{-5}$ \\
\bottomrule
\end{tabular*}
\end{table}

\paragraph{AMBER.}
The volumetric adaptation uses an evolving tetrahedral graph, retaining the initial coarse graph and coarse/fine connections.
The latent width is 64 with 20 message-passing blocks.
FEM response features are displacement magnitude for elasticity and temperature for heat conduction.
Three predict--remesh iterations use damping factor 0.618, with the intermediate mesh solved before each prediction.
Training employs Adam, a replay buffer capped at 500 mesh states, eight newly rolled-out examples at each refresh, and refreshes every five epochs.
Gradient norms are clipped at 0.5 and edge dropout is 0.1.
The six-family training budget is 100 epochs and 12,800 updates.
Sizing supervision is projected to interpolated mesh vertices.
Validation sizing performance selects the checkpoint.
Thermal inputs use the actual cold/hot CAD regions.
The final predicted field generates a quadratic tetrahedral evaluation mesh, and its independent-reference errors use that final mesh's FEM fields.

\paragraph{LAMG.}
The coarse mesh supplies displacement magnitude for elasticity and temperature-gradient magnitude for heat conduction.
These scalar values are transferred to 10,000 fixed geometry-derived query points.
They are normalized by the per-instance 99th percentile and transformed by the logarithm of one plus the normalized value.
A width-16 encoder, two message-passing layers, and a scalar decoder predict log sizing.
Graphs use 32-neighbor connectivity.
The coarse size is 15\,mm for PlateHoles and 8\,mm for the other families.
Training uses Adam with batch size 16, 300 epochs, cosine learning-rate decay, mean-squared log-size loss, and gradient-norm clipping at 1.0.
The validation sizing loss selects the checkpoint.
The predicted field is exported for final meshing and the coarse physical solve contributes to online generation time.

\paragraph{Image.}
The geometric input consists of four channels on a $48^3$ grid, occupancy and normalized spatial coordinates.
A three-dimensional U-Net with base width 16 predicts dense log sizing, interpolated to 10,000 fixed query points for field export.
The four-channel specification is used throughout the family and composition comparisons.
Training uses Adam with batch size two, 200 epochs, cosine learning-rate decay, masked mean-squared log-size loss, and gradient-norm clipping at 1.0.
The lowest validation loss selects the checkpoint.
Voxelization, prediction, sizing export, budget calibration, and final meshing contribute to its online time.

\paragraph{Uniform and Curvature.}
Uniform assigns a constant global size.
Curvature enables Gmsh's geometric-curvature sizing with 12 elements per full angular turn.
Both use the same CADs, physical boundary assignments, element targets, and final quadratic-element evaluation as the learned methods.
Global sizing calibration enforces the common $\pm3\%$ element tolerance.

\paragraph{Meshing and FEM.}
The surface and volume meshing algorithms are Gmsh algorithms 6 and 1.
Final meshes contain straight-sided second-order tetrahedra with element order two and linear second-order geometry.
Background-field methods disable sizing from points, curvature, and boundary extension.
Curvature enables its defining geometric sizing source.
Physical node and surface groups transfer loads, constraints, and prescribed temperatures to the generated mesh.
CalculiX performs the final elastic or steady thermal solve, and linear SPR supplies the recovered-error evaluation for quadratic elasticity.
Network prediction, field export, all calibration attempts, final meshing, method-required online FEM, and accuracy-evaluation FEM are recorded as separate timing stages.

\paragraph{Composition-source training.}
The learned methods use the common 840/120 source split.
AMBER trains for 200 epochs and 25,600 updates, with source validation selecting the highest initial-state sizing coefficient of determination.
Image and LAMG retain their six-family architecture and training settings, with an 8\,mm coarse mesh for LAMG.
Source validation selects Image epoch 43 and LAMG epoch 281.
All three methods evaluate the frozen 240 target conditions after source selection.

%% file: sec/extended_evaluation.tex
\section{Additional Mesh and Physical Results}
\label{sec:supp:results}

\subsection{Paired Test-CAD Statistics}
\label{sec:supp:paired}
The six-family statistics use all 360 frozen test CADs. Every resample preserves the pairing of the evaluated methods on a CAD. We draw 10,000 bootstrap resamples within each family and report percentile intervals for the relative reduction in mean error. The aggregate ZZ interval preserves the six equal-sized family strata. Composition-study resampling is described in Section~\ref{sec:supp:generalization}.

The aggregate mean ZZ reduction relative to AMBER is 14.75\%, with a 95\% CAD-paired interval of [13.68\%, 15.83\%]. The tables report the corresponding family-level ZZ and physical-field intervals, together with the number of lower-error CADs. These intervals characterize variation across test CADs with the fitted model weights fixed.

The 312 lower-ZZ CADs out of 360 connect the aggregate reduction to its distribution across individual geometries.
Family-stratified resampling preserves the equal contribution of the six test sets to the overall mean.
Within a family, using the same sampled CAD indices for both methods retains the comparison between meshes generated for the same physical problem and element target.
The family-level physical-error tables apply this pairing to each downstream field metric as well.
\input{tables/paired_elastic}
\input{tables/paired_thermal}
\input{tables/budget_audit}

\begin{figure*}[t]
\centering
\includegraphics[width=\textwidth]{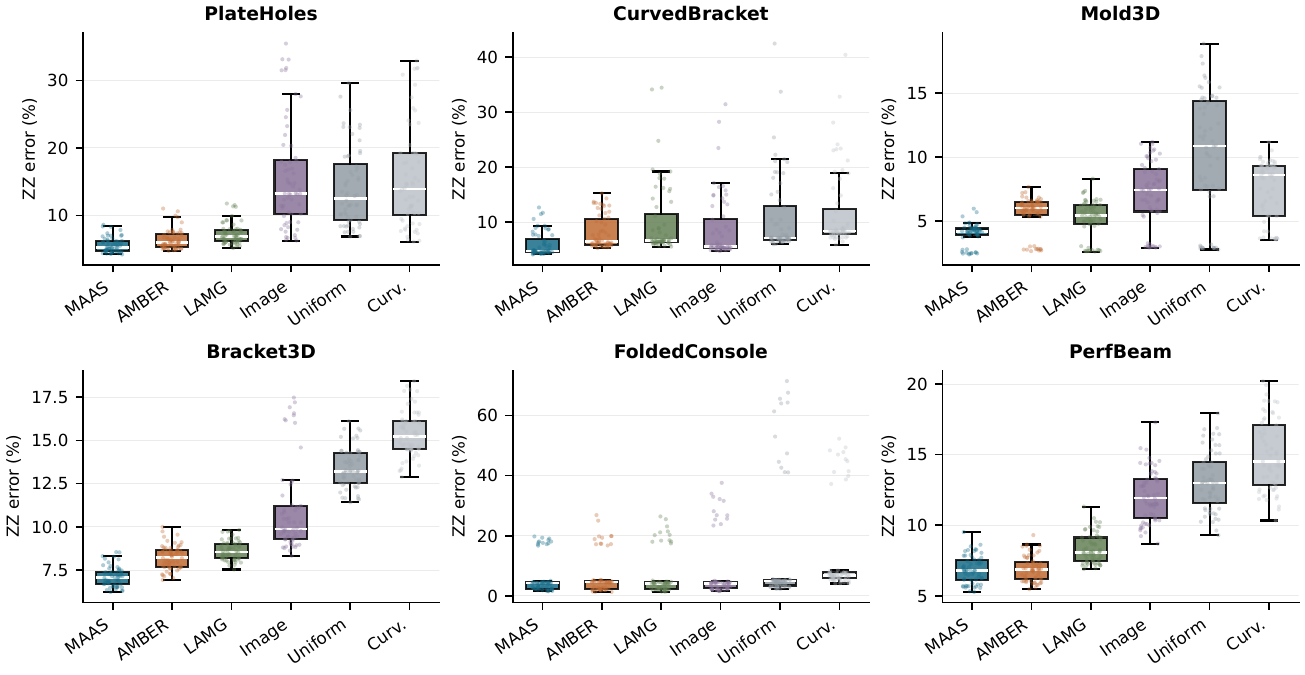}
\caption{Complete six-family ZZ distributions over 60 test CADs per method and family. Boxes show the median and interquartile range, whiskers extend to 1.5 times that range, and dots show every test CAD. The meshes use the shared per-CAD element targets.}
\label{fig:supp:zz_distributions}
\end{figure*}

\subsection{Additional Final-Mesh Comparisons}
\begin{figure*}[t]
\centering
\includegraphics[width=\textwidth]{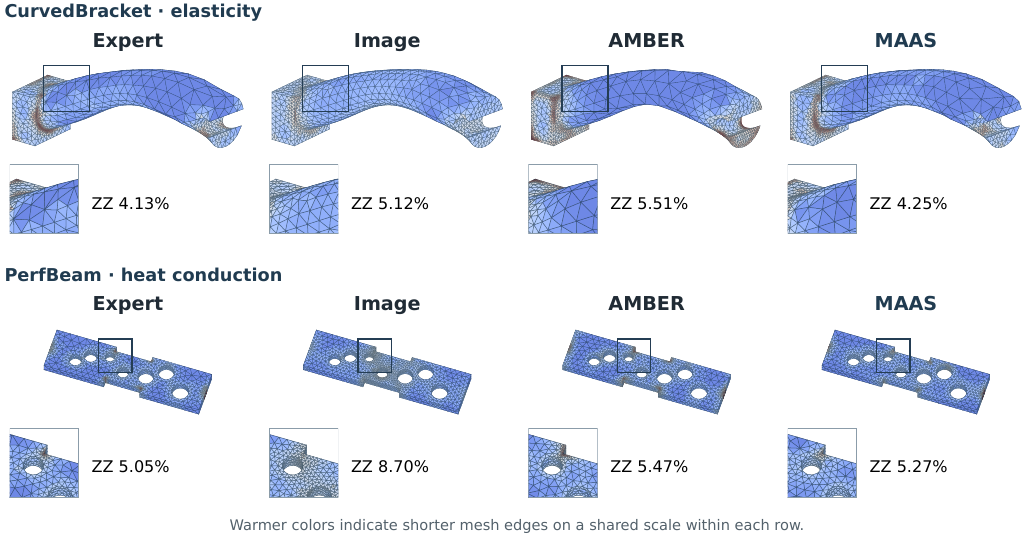}
\caption{Additional matched-budget final meshes on held-out CurvedBracket and PerfBeam CADs. Methods share the view and zoom region within each row. Warmer colors indicate shorter surface edges on a common row-wise scale. The labels give each displayed final mesh's ZZ estimate.}
\label{fig:supp:mesh_structure}
\end{figure*}
The four columns compare the Expert mesh, Image, AMBER, and MAAS on the same physical problem.
The local windows show differences in element spacing and size transitions under the shared element target.

\subsection{Thermal Accuracy on Common Volume Positions}

\begin{figure*}[t]
\centering
\includegraphics[width=\textwidth]{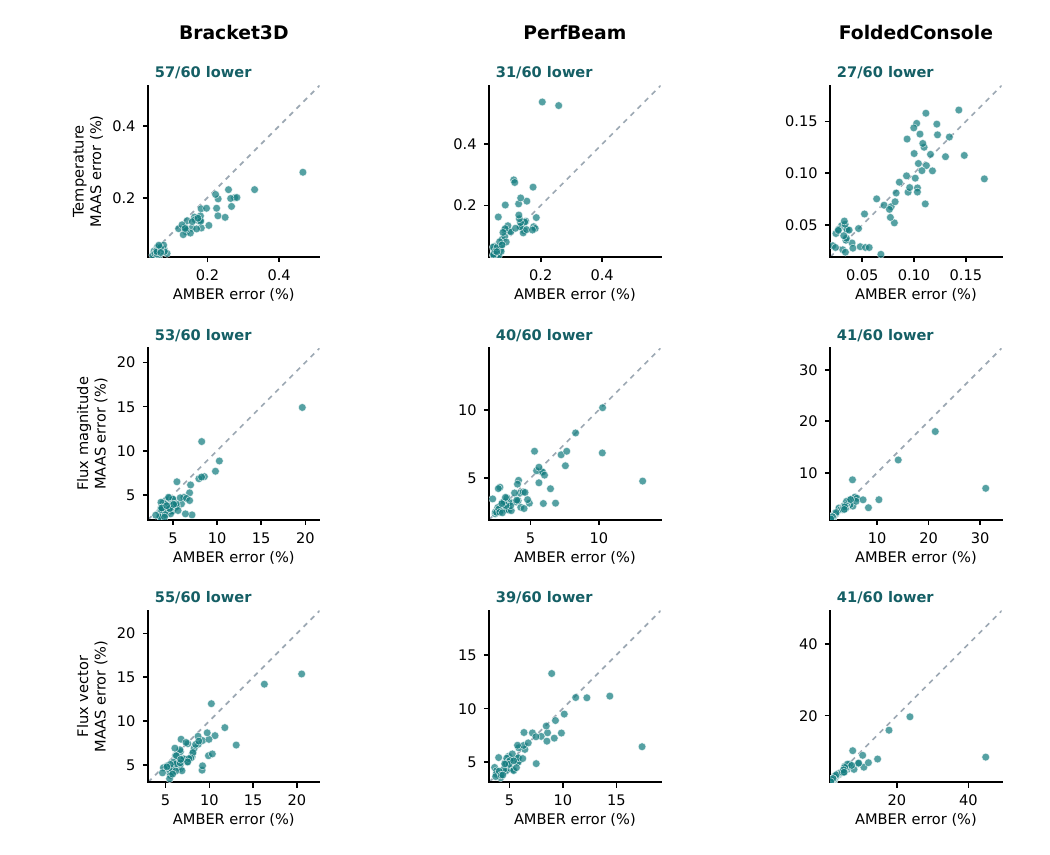}
\caption{CAD-paired common-volume thermal errors for all 180 test CADs. Each dot compares MAAS and AMBER on the same CAD, reference queries, and integer element target. Points below the dashed equality line have lower MAAS error. Rows show temperature, heat-flux magnitude, and heat-flux vector.}
\label{fig:supp:thermal_common_pairs}
\end{figure*}

Table~\ref{tab:supp:thermal_common} gives all seven methods at the common volume positions defined in Section~\ref{sec:supp:thermal_reference}. Temperature RMSE uses the square root of the weighted mean squared temperature difference and is reported in degrees Celsius. The paired plots in Figure~\ref{fig:supp:thermal_common_pairs} preserve each CAD and its element target. Heat-flux-magnitude error is lower than AMBER on 53, 40, and 41 of 60 Bracket3D, PerfBeam, and FoldedConsole CADs, respectively. The corresponding mean-error reductions are 19.7\%, 12.0\%, and 20.0\%.
\input{tables/thermal_common_results}

The derivative-based flux measurements reveal errors that can be small in the temperature field itself.
On PerfBeam, AMBER has the lower temperature error, while \method{} has the lower heat-flux magnitude and vector errors.
On FoldedConsole, LAMG has the lowest temperature error among the compared generators, while \method{} has the lowest flux errors.
These results separate accuracy of the scalar solution from accuracy of its spatial variation, which determines heat transport.

\subsection{Changing the Load on a Fixed Geometry}
\label{sec:supp:mold3d_bc}
The Mold3D comparison in the main paper keeps the CAD, material, fixed left-side surfaces, and 1\,MPa pressure magnitude unchanged.
BC-1 loads port C, and BC-2 loads port D.
Both use the same 10,000 initial CAD points and the frozen family model.
Expert is generated by ZZ-driven adaptation under each condition.
For BC-2, its final sizing field is globally rescaled to match the BC-1 target of 6,988 tetrahedra. All four displayed meshes are within 0.3\% of this target.

\begin{table}[t]
\centering
\footnotesize
\setlength{\tabcolsep}{3pt}
\caption{Local mesh spacing when pressure moves between Mold3D ports C and D. Edge lengths are area-weighted medians on the exterior surface within 3\,mm of each port wall.}
\label{tab:supp:mold3d_bc}
\begin{tabular*}{\columnwidth}{@{\extracolsep{\fill}}llrrr@{}}
\toprule
Load & Method & Elements & Port C (mm) & Port D (mm) \\
\midrule

C & Expert & 6,988 & 1.83 & 4.51 \\
C & MAAS & 6,980 & 1.70 & 4.46 \\
\midrule
D & Expert & 6,968 & 2.81 & 1.73 \\
D & MAAS & 7,005 & 3.13 & 1.64 \\
\bottomrule
\end{tabular*}
\end{table}

For each exterior triangle, local spacing is the mean of its three edge lengths.
The neighborhood of a port contains triangles whose centroids lie within the port radius plus 3\,mm of its axis, across the full thickness.
Surface-area weighting gives equal physical regions comparable influence despite their different triangle counts.
When pressure moves to port D, both methods shorten edges around D and lengthen them around C.
This paired change shows resolution being redistributed between two features on an unchanged geometry.

\subsection{Extended Final-FEM Field Comparisons}
\label{sec:supp:fields}
The main-paper error comparison uses the budget-median PlateHoles and Bracket3D CADs.
It maps nodal absolute field errors with IDW reference transfer to percentages of the reference field's 99th percentile.
Image, LAMG, AMBER, and MAAS share logarithmic color limits from one-thousandth of their pooled 99th-percentile error to that percentile itself.
The common inset region is determined from the reference field's upper one-percent region.
Panel values give the relative L2 errors over all final-mesh nodes.

One test CAD per family is selected at the median Expert element budget, independently of the measured errors. The reference column shows the refined-reference physical field divided by its nodal 99th percentile. Method columns show absolute scalar field differences after transferring the reference to the method's final-mesh nodes using 12-neighbor inverse-square interpolation. Elasticity uses von Mises stress and heat conduction uses saved nodal heat-flux magnitude. Error colors are percentages of the corresponding reference-field 99th percentile. The two methods share a color scale within each row, saturated at their combined 99th error percentile. Panel labels report nodal relative L2 diagnostics. The common-volume thermal field evaluation is defined in Section~\ref{sec:supp:thermal_reference} and reported in Table~\ref{tab:supp:thermal_common}.

The reference-field columns show where stresses and heat flow concentrate in each geometry, while the adjacent error maps locate the departures produced by each final mesh.
Using the same viewpoint and within-row error scale makes the spatial extent and magnitude of these departures comparable.
The representative CAD is selected by element budget before considering its measured field error.
The complete 60-CAD means and paired distributions provide the quantitative comparison associated with each displayed family.

\begin{figure*}[p]
\centering
\includegraphics[width=.84\textwidth]{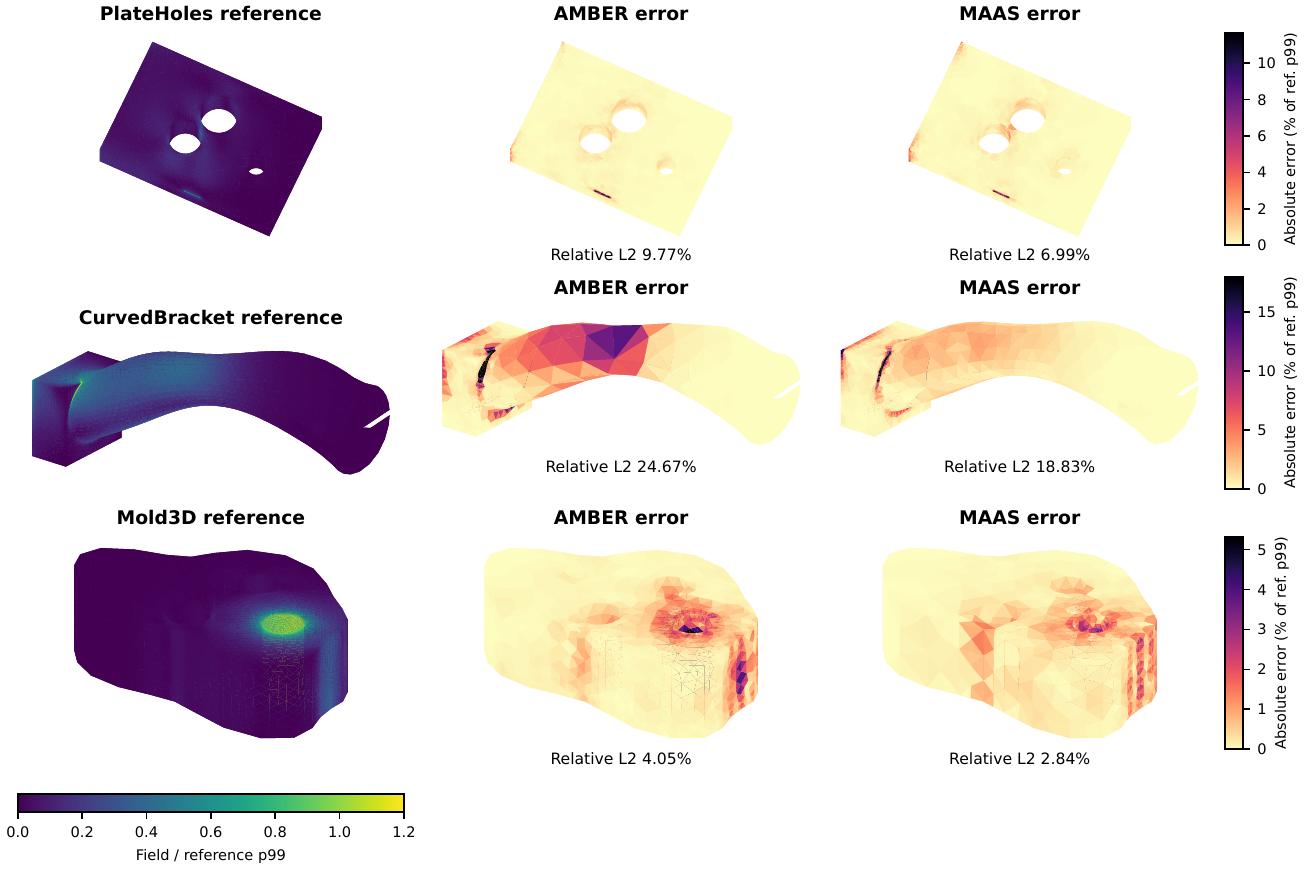}
\caption{Final-FEM stress fields and errors on the budget-median test CAD of each elastic family. Reference, AMBER, and MAAS use a common view. Each row shares the error color scale between methods.}
\label{fig:supp:elastic_fields}
\end{figure*}

\begin{figure*}[p]
\centering
\includegraphics[width=.84\textwidth]{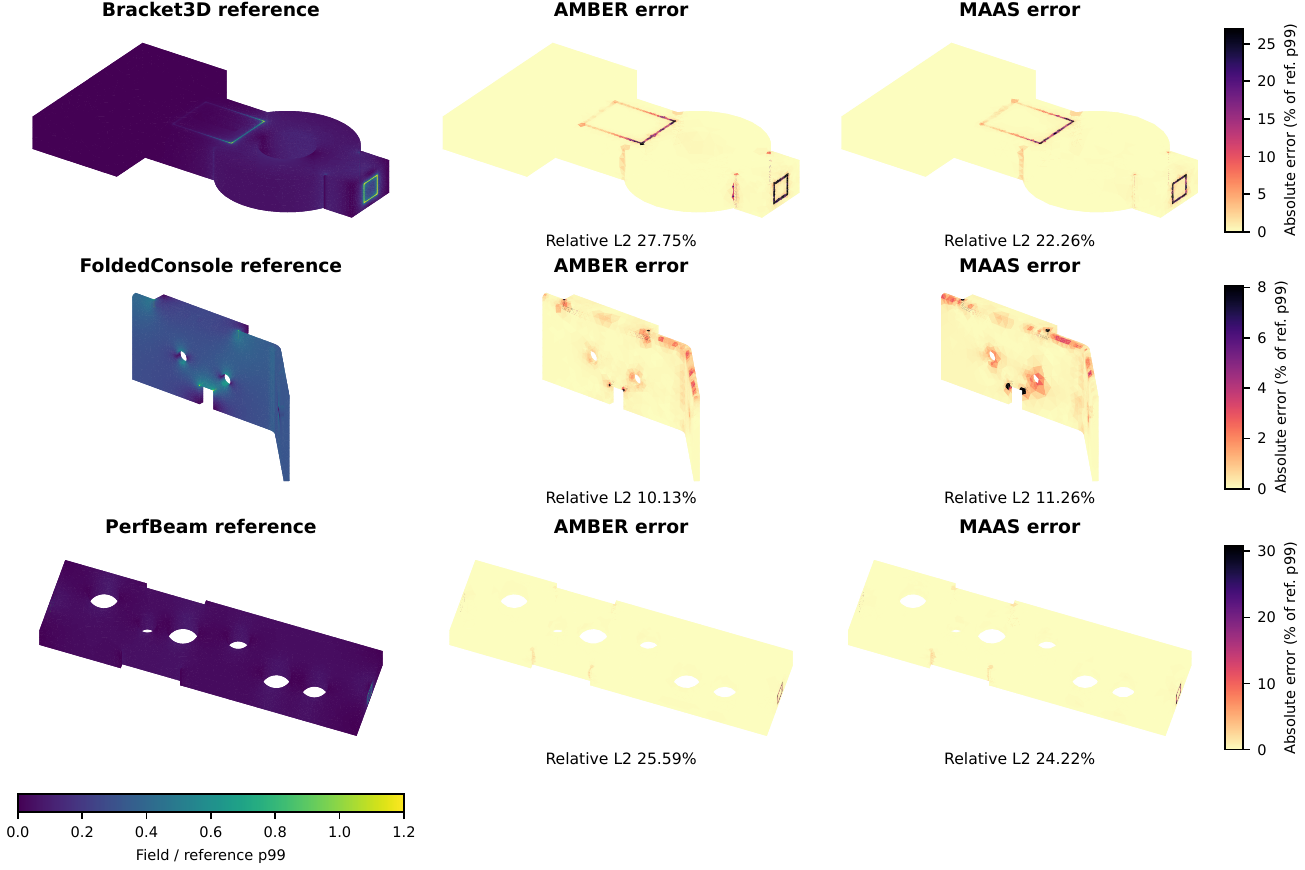}
\caption{Nodal final-FEM heat-flux-magnitude errors on the budget-median test CAD of each thermal family, using IDW reference transfer and shared per-CAD element targets.}
\label{fig:supp:thermal_fields}
\end{figure*}
\FloatBarrier

%% file: tables/paired_elastic.tex
\begin{table}[t]
\centering
\footnotesize
\setlength{\tabcolsep}{2pt}
\caption{Paired elasticity test results relative to AMBER. Reduction is the percentage decrease in mean error. Brackets give 95\% CAD-paired bootstrap intervals from 10,000 resamples. Wins count lower-error CADs out of 60.}
\label{tab:supp:paired_elastic}
\begin{tabular*}{\columnwidth}{@{\extracolsep{\fill}}llrr@{}}
\toprule
Scenario & Metric & Reduction [95\% CI] & Wins \\
\midrule
PlateHoles & ZZ & 12.4 [11.2, 13.7] & 60 \\
 & E & 17.6 [15.1, 20.2] & 59 \\
 & disp & 12.3 [8.4, 15.8] & 48 \\
 & vm & 14.0 [11.4, 16.6] & 55 \\
\midrule
CurvedBr. & ZZ & 27.9 [25.7, 30.0] & 60 \\
 & E & 45.9 [40.3, 50.6] & 50 \\
 & disp & 45.9 [41.6, 50.0] & 57 \\
 & vm & 11.5 [8.8, 14.4] & 51 \\
\midrule
Mold3D & ZZ & 27.4 [25.6, 29.2] & 60 \\
 & E & 32.2 [25.3, 37.2] & 48 \\
 & disp & 27.7 [23.7, 31.2] & 48 \\
 & vm & 11.4 [7.9, 15.5] & 47 \\
\bottomrule
\end{tabular*}
\end{table}

%% file: tables/paired_thermal.tex
\begin{table}[t]
\centering\footnotesize
\setlength{\tabcolsep}{2pt}
\caption{Paired thermal results relative to AMBER. Reduction gives the decrease in mean error with 95\% paired-bootstrap intervals. Wins count lower-error CADs out of 60. Thermal fields use common-volume C3D10 evaluation.}
\label{tab:supp:paired_thermal}
\begin{tabular*}{\columnwidth}{@{\extracolsep{\fill}}llrr@{}}
\toprule
Scenario & Metric & Reduction [95\% CI] & Wins \\
\midrule
Bracket3D & ZZ & 13.6 [12.8, 14.4] & 60 \\
 & Temp & 23.5 [19.8, 27.0] & 57 \\
 & $|q|$ & 19.7 [15.0, 24.2] & 53 \\
 & $q$ & 19.4 [15.5, 23.2] & 55 \\
\midrule
PerfBeam & ZZ & 0.8 [-0.2, 1.7] & 37 \\
 & Temp & -23.7 [-40.8, -8.1] & 31 \\
 & $|q|$ & 12.0 [5.2, 19.3] & 40 \\
 & $q$ & 6.8 [0.8, 13.4] & 39 \\
\midrule
FoldedCo. & ZZ & 6.1 [0.9, 11.5] & 35 \\
 & Temp & -0.7 [-7.9, 6.6] & 27 \\
 & $|q|$ & 20.0 [6.5, 33.9] & 41 \\
 & $q$ & 21.9 [9.3, 35.9] & 41 \\
\bottomrule
\end{tabular*}
\end{table}

%% file: tables/budget_audit.tex
\begin{table}[t]
\centering
\footnotesize
\setlength{\tabcolsep}{2pt}
\caption{Element-budget audit on the six-family test sets. Target mean is the Expert tetrahedron count averaged over 60 CADs. Each deviation is the largest absolute per-CAD percentage difference from its integer target.}
\label{tab:supp:budget_audit}
\begin{tabular*}{\columnwidth}{@{\extracolsep{\fill}}lrrr@{}}
\toprule
Scenario & Target mean & MAAS dev. & AMBER dev. \\
\midrule
PlateHoles & 10,696 & 2.982 & 2.984 \\
CurvedBr. & 4,526 & 2.891 & 2.946 \\
Mold3D & 6,671 & 2.934 & 2.926 \\
Bracket3D & 11,723 & 2.973 & 2.984 \\
FoldedCo. & 5,198 & 2.995 & 2.924 \\
PerfBeam & 10,939 & 3.000 & 2.959 \\
\bottomrule
\end{tabular*}
\end{table}

%% file: tables/thermal_common_results.tex
\begin{table}[t]
\centering\footnotesize
\setlength{\tabcolsep}{3pt}
\caption{Common-volume thermal accuracy on 60 test CADs per family. Temperature, flux magnitude, and flux vector are relative L2 percentages. RMSE is temperature error in $^{\circ}$C. Bold identifies the best compared generator. Expert is the same-budget adaptive reference mesh.}
\label{tab:supp:thermal_common}
\begin{tabular*}{\columnwidth}{@{\extracolsep{\fill}}lrrrr@{}}
\toprule
Method & Temp & RMSE & $|q|$ & $q$ \\
\midrule
\rowcolor[gray]{0.94}\multicolumn{5}{c}{\emph{Bracket3D}} \\
Expert & 0.098 & 0.094 & 4.210 & 6.045 \\
\textbf{\method{}} & \textbf{0.110} & \textbf{0.106} & \textbf{4.317} & \textbf{6.236} \\
AMBER & 0.143 & 0.137 & 5.378 & 7.736 \\
LAMG & 0.212 & 0.205 & 5.362 & 8.001 \\
Image & 0.479 & 0.445 & 7.541 & 11.020 \\
Uniform & 0.683 & 0.651 & 9.950 & 14.575 \\
Curvature & 0.968 & 0.916 & 11.864 & 17.186 \\
\multicolumn{5}{l}{Common volume, mean/minimum 99.43\% / 96.34\%} \\
\midrule
\rowcolor[gray]{0.94}\multicolumn{5}{c}{\emph{PerfBeam}} \\
Expert & 0.094 & 0.106 & 3.830 & 5.446 \\
\textbf{\method{}} & 0.122 & 0.139 & \textbf{3.946} & \textbf{5.898} \\
AMBER & \textbf{0.099} & \textbf{0.111} & 4.484 & 6.329 \\
LAMG & 0.193 & 0.214 & 4.961 & 7.376 \\
Image & 0.520 & 0.576 & 7.759 & 11.687 \\
Uniform & 0.581 & 0.645 & 8.784 & 13.385 \\
Curvature & 0.939 & 1.043 & 10.778 & 16.023 \\
\multicolumn{5}{l}{Common volume, mean/minimum 99.85\% / 99.55\%} \\
\midrule
\rowcolor[gray]{0.94}\multicolumn{5}{c}{\emph{FoldedConsole}} \\
Expert & 0.062 & 0.085 & 2.775 & 4.116 \\
\textbf{\method{}} & 0.078 & 0.105 & \textbf{3.391} & \textbf{4.731} \\
AMBER & 0.078 & 0.106 & 4.240 & 6.058 \\
LAMG & \textbf{0.070} & \textbf{0.095} & 3.809 & 5.402 \\
Image & 0.089 & 0.127 & 5.750 & 9.528 \\
Uniform & 0.141 & 0.213 & 12.922 & 18.412 \\
Curvature & 0.295 & 0.440 & 11.579 & 17.160 \\
\multicolumn{5}{l}{Common volume, mean/minimum 99.38\% / 99.11\%} \\
\bottomrule
\end{tabular*}
\end{table}

%% file: tables/paired_composition.tex
\begin{table}[t]
\centering
\footnotesize
\setlength{\tabcolsep}{2pt}
\caption{Paired composition errors relative to LAMG. Each cell contains 60 CADs. Brackets show 95\% CAD-bootstrap intervals for the relative reduction in mean error (\%). Flux uses the three-component vector field.}
\label{tab:supp:paired_composition}
\begin{tabular*}{\columnwidth}{@{\extracolsep{\fill}}llrr@{}}
\toprule
Cell & Metric & Reduction [95\% CI] & Wins \\
\midrule
G0B0 & ZZ & 22.9 [22.3, 23.5] & 60 \\
 & temp & 28.2 [26.1, 30.2] & 60 \\
 & flux & 22.5 [21.6, 23.4] & 60 \\
\midrule
G0B1 & ZZ & 22.5 [21.7, 23.3] & 60 \\
 & temp & 30.2 [27.2, 33.2] & 60 \\
 & flux & 25.2 [24.0, 26.5] & 60 \\
\midrule
G1B0 & ZZ & 23.9 [23.0, 24.9] & 60 \\
 & temp & 33.6 [31.4, 35.8] & 60 \\
 & flux & 25.1 [24.0, 26.2] & 60 \\
\midrule
G1B1 & ZZ & 23.5 [22.5, 24.6] & 60 \\
 & temp & 33.6 [30.7, 36.3] & 60 \\
 & flux & 27.4 [25.7, 29.1] & 60 \\
\bottomrule
\end{tabular*}
\end{table}

%% file: tables/online_cost_results.tex
\begin{tabular*}{\columnwidth}{@{\extracolsep{\fill}}lrrrrr@{}}
\toprule
Method & Input & FEM+feat. & Calib./mesh & 1T & 8T \\
\midrule
MAAS & 1.678 & 0.000 & 1.501 & 3.613 & 3.179 \\
LAMG & 0.331 & 2.936 & 1.408 & 5.318 & 4.675 \\
AMBER & 0.888 & 7.285 & 1.213 & 10.061 & 9.386 \\
Image & 0.595 & 0.000 & 1.487 & 2.481 & 2.082 \\
Uniform & 0.000 & 0.000 & 0.871 & 1.079 & 0.872 \\
Curvature & 0.000 & 0.000 & 1.413 & 2.243 & 1.413 \\
\midrule
Expert & 22.562 & 25.204 & 2.601 & -- & 50.367 \\
\bottomrule
\end{tabular*}

%% file: tables/ablation_results.tex
\begin{table}[!t]
\centering
\footnotesize
\setlength{\tabcolsep}{2pt}
\caption{Four-configuration ablations on 60 test CADs per family (\%). Disp., stress, and energy use the refined elastic reference. Temperature and flux use common-volume C3D10 evaluation. Flux mag./vec. denote magnitude/vector errors.}
\label{tab:supp:ablation}
\begin{tabular*}{\columnwidth}{@{\extracolsep{\fill}}lrrrr@{}}
\toprule
\multicolumn{5}{c}{\textbf{PlateHoles}} \\
Configuration & ZZ & Disp. & Stress & Energy \\
\midrule
Full \method{} & \textbf{5.5772} & \textbf{0.5736} & 7.6903 & \textbf{0.7002} \\
Fixed points & 5.6878 & 0.6371 & 7.7554 & 0.7539 \\
No BC & 8.7460 & 0.9822 & 10.5706 & 1.4750 \\
No response & 5.5842 & 0.5961 & \textbf{7.6864} & 0.7054 \\
\bottomrule
\end{tabular*}
\smallskip
\begin{tabular*}{\columnwidth}{@{\extracolsep{\fill}}lrrrr@{}}
\toprule
\multicolumn{5}{c}{\textbf{PerfBeam}} \\
Configuration & ZZ & Temp. & Flux mag. & Flux vec. \\
\midrule
Full \method{} & 6.8578 & \textbf{0.1222} & \textbf{3.9460} & \textbf{5.8990} \\
Fixed points & 7.7281 & 0.1493 & 4.8620 & 7.0398 \\
No BC & 8.9307 & 0.2429 & 5.7514 & 8.4446 \\
No response & \textbf{6.8322} & 0.1275 & 4.0837 & 5.9398 \\
\bottomrule
\end{tabular*}
\end{table}

%% file: tables/thermal_control_results.tex
\begin{table}[t]
\centering\footnotesize
\setlength{\tabcolsep}{2pt}
\caption{Complete thermal fields for the controlled studies, averaged over 60 test CADs per configuration (\%). Within each family, every configuration uses the same common valid reference-volume queries.}
\label{tab:supp:thermal_controls}
\begin{tabular*}{\columnwidth}{@{\extracolsep{\fill}}lrrrr@{}}
\toprule
Configuration & ZZ & Temp & $|q|$ & $q$ \\
\midrule
\rowcolor[gray]{0.94}\multicolumn{5}{c}{\emph{Bracket3D}} \\
Full \method{} & 7.113 & 0.110 & 4.317 & 6.237 \\
Fixed 10k & 7.919 & 0.148 & 4.883 & 7.212 \\
Fixed 20k & 7.738 & 0.140 & 4.895 & 6.917 \\
Fixed 50k & 7.615 & 0.140 & 4.745 & 6.746 \\
\multicolumn{5}{l}{Common volume, mean/minimum 99.66\% / 97.95\%} \\
\midrule
\rowcolor[gray]{0.94}\multicolumn{5}{c}{\emph{PerfBeam}} \\
Full \method{} & 6.858 & 0.122 & 3.946 & 5.899 \\
Fixed 10k & 7.728 & 0.149 & 4.862 & 7.040 \\
Constant BC & 8.931 & 0.243 & 5.751 & 8.445 \\
Without both & 6.832 & 0.127 & 4.084 & 5.940 \\
Without physical loss & 6.852 & 0.135 & 4.141 & 6.112 \\
Without FiLM & 6.860 & 0.132 & 3.998 & 5.938 \\
MAAS 3k & 7.294 & 0.154 & 4.482 & 6.483 \\
MAAS 5k & 7.020 & 0.147 & 4.262 & 6.211 \\
MAAS seed 2 & 6.852 & 0.122 & 4.045 & 5.835 \\
MAAS seed 3 & 6.853 & 0.128 & 3.887 & 5.660 \\
\multicolumn{5}{l}{Common volume, mean/minimum 99.93\% / 99.76\%} \\
\bottomrule
\end{tabular*}
\end{table}

%% file: tables/physical_path_factorial_results.tex
\begin{table}[!t]
\centering
\caption{Independent physical-supervision and FiLM-feedback controls on 60 test CADs per family (\%). Thermal flux uses common-volume C3D10 evaluation.}
\label{tab:supp:physical_path_factorial}
\footnotesize
\setlength{\tabcolsep}{2pt}
\begin{tabular*}{\columnwidth}{@{\extracolsep{\fill}}lrrrr@{}}
\toprule
& \multicolumn{2}{c}{PlateHoles} & \multicolumn{2}{c}{PerfBeam} \\
Configuration & ZZ & Stress & ZZ & Flux \\
\midrule
Full \method{} & 5.577 & 7.690 & 6.858 & 3.946 \\
Without physical loss & 5.577 & 7.681 & 6.852 & 4.141 \\
Without feedback & 5.571 & 7.729 & 6.860 & 3.998 \\
Without both & 5.584 & 7.686 & 6.832 & 4.084 \\
\bottomrule
\end{tabular*}
\end{table}

%% file: tables/physical_prediction_diagnostics.tex
\begin{table}[t]
\centering
\footnotesize
\setlength{\tabcolsep}{2pt}
\caption{Auxiliary-response and FiLM diagnostics on all 60 validation CADs at each selected checkpoint. Response is the relative L2 error against the initial-seed FEM supervision, in percent. FiLM is the relative feature change, in percent. Logh RMS is the root-mean-square change in predicted log sizes when FiLM is bypassed.}
\label{tab:supp:physical_diagnostics}
\begin{tabular*}{\columnwidth}{@{\extracolsep{\fill}}llrrr@{}}
\toprule
Scenario & Configuration & Response & FiLM & Logh RMS \\
\midrule
PlateHoles & Full & 22.49 & 2.45 & 0.0078 \\
 & Without loss & 103.60 & 2.19 & 0.0119 \\
 & Without feedback & 22.48 & 0.00 & 0.0000 \\
\midrule
PerfBeam & Full & 7.41 & 2.25 & 0.0046 \\
 & Without loss & 101.75 & 0.70 & 0.0020 \\
 & Without feedback & 7.52 & 0.00 & 0.0000 \\
\bottomrule
\end{tabular*}
\end{table}

%% file: tables/seed_stability_results.tex
\begin{table*}[t]
\centering
\caption{Training-seed comparison across all six families. ZZ error is reported as the mean $\pm$ sample standard deviation over three independently trained models (\%). Each model is selected on its validation split and evaluated on the same 60 test CADs per family. Bold indicates the lowest mean in each row.}
\label{tab:supp:seed_stability}
\small
\setlength{\tabcolsep}{3pt}
\renewcommand{\arraystretch}{1.08}
\begin{tabular*}{\textwidth}{@{\extracolsep{\fill}}lrrrr@{}}
\toprule
Scenario & \method{} & AMBER & LAMG & Image \\
\midrule
PlateHoles & $\boldsymbol{5.571 \pm 0.010}$ & $6.427 \pm 0.081$ & $8.462 \pm 1.321$ & $15.325 \pm 0.387$ \\
CurvedBracket & $\boldsymbol{5.883 \pm 0.044}$ & $7.898 \pm 0.300$ & $10.311 \pm 0.462$ & $8.650 \pm 0.142$ \\
Mold3D & $\boldsymbol{4.022 \pm 0.013}$ & $6.039 \pm 0.452$ & $5.370 \pm 0.197$ & $7.085 \pm 0.078$ \\
Bracket3D & $\boldsymbol{7.122 \pm 0.011}$ & $8.147 \pm 0.152$ & $8.660 \pm 0.046$ & $10.894 \pm 0.114$ \\
PerfBeam & $\boldsymbol{6.854 \pm 0.003}$ & $6.991 \pm 0.085$ & $8.362 \pm 0.015$ & $11.974 \pm 0.104$ \\
FoldedConsole & $\boldsymbol{6.360 \pm 0.111}$ & $6.970 \pm 0.286$ & $6.723 \pm 0.079$ & $8.159 \pm 0.350$ \\
\bottomrule
\end{tabular*}
\end{table*}

%% file: tables/seed_physical_results.tex
\begin{table*}[t]
\centering
\caption{Final-FEM physical errors over three training seeds (mean $\pm$ sample standard deviation, \%). Displacement uses magnitude, stress uses von Mises, and energy uses the refined reference. Thermal fields use common volume positions across all four methods and three seeds. All metrics are lower-is-better; bold indicates the lowest mean in each row.}
\label{tab:supp:seed_physical}
\small
\setlength{\tabcolsep}{3pt}
\renewcommand{\arraystretch}{1.08}
\begin{tabular*}{\textwidth}{@{\extracolsep{\fill}}llrrrr@{}}
\toprule
Scenario & Metric & \method{} & AMBER & LAMG & Image \\
\midrule
\multirow{3}{*}{PlateHoles} & Displacement & $\boldsymbol{0.581 \pm 0.007}$ & $0.704 \pm 0.044$ & $0.981 \pm 0.075$ & $0.680 \pm 0.009$ \\
 & Stress & $\boldsymbol{7.662 \pm 0.042}$ & $8.758 \pm 0.239$ & $12.059 \pm 2.340$ & $19.527 \pm 0.508$ \\
 & Energy & $\boldsymbol{0.702 \pm 0.003}$ & $0.889 \pm 0.034$ & $1.443 \pm 0.249$ & $3.917 \pm 0.211$ \\
\midrule
\multirow{3}{*}{CurvedBracket} & Displacement & $4.086 \pm 0.132$ & $7.364 \pm 0.827$ & $4.783 \pm 0.805$ & $\boldsymbol{3.981 \pm 0.113}$ \\
 & Stress & $\boldsymbol{14.828 \pm 0.117}$ & $17.099 \pm 0.315$ & $21.194 \pm 1.062$ & $20.386 \pm 0.378$ \\
 & Energy & $\boldsymbol{2.963 \pm 0.097}$ & $5.465 \pm 0.789$ & $4.251 \pm 0.632$ & $3.331 \pm 0.048$ \\
\midrule
\multirow{3}{*}{Mold3D} & Displacement & $\boldsymbol{1.277 \pm 0.013}$ & $2.037 \pm 0.253$ & $6.279 \pm 2.824$ & $3.655 \pm 0.141$ \\
 & Stress & $\boldsymbol{5.529 \pm 0.035}$ & $6.506 \pm 0.293$ & $7.330 \pm 0.209$ & $8.912 \pm 0.056$ \\
 & Energy & $\boldsymbol{1.110 \pm 0.024}$ & $2.056 \pm 0.329$ & $2.148 \pm 0.160$ & $2.922 \pm 0.062$ \\
\midrule
\multirow{3}{*}{Bracket3D} & Temperature & $\boldsymbol{0.1107 \pm 0.0016}$ & $0.1406 \pm 0.0106$ & $0.2157 \pm 0.0038$ & $0.4895 \pm 0.0226$ \\
 & Flux magnitude & $\boldsymbol{4.370 \pm 0.056}$ & $5.259 \pm 0.188$ & $5.490 \pm 0.169$ & $7.400 \pm 0.208$ \\
 & Flux vector & $\boldsymbol{6.262 \pm 0.035}$ & $7.540 \pm 0.289$ & $8.076 \pm 0.172$ & $10.820 \pm 0.308$ \\
\midrule
\multirow{3}{*}{PerfBeam} & Temperature & $0.1241 \pm 0.0033$ & $\boldsymbol{0.0970 \pm 0.0020}$ & $0.1911 \pm 0.0019$ & $0.5034 \pm 0.0158$ \\
 & Flux magnitude & $\boldsymbol{3.959 \pm 0.080}$ & $4.425 \pm 0.079$ & $4.968 \pm 0.036$ & $7.689 \pm 0.123$ \\
 & Flux vector & $\boldsymbol{5.798 \pm 0.124}$ & $6.387 \pm 0.116$ & $7.386 \pm 0.064$ & $11.691 \pm 0.042$ \\
\midrule
\multirow{3}{*}{FoldedConsole} & Temperature & $0.0781 \pm 0.0004$ & $0.0831 \pm 0.0073$ & $\boldsymbol{0.0706 \pm 0.0009}$ & $0.0889 \pm 0.0002$ \\
 & Flux magnitude & $\boldsymbol{3.381 \pm 0.031}$ & $4.117 \pm 0.372$ & $3.782 \pm 0.229$ & $5.533 \pm 0.211$ \\
 & Flux vector & $\boldsymbol{4.774 \pm 0.057}$ & $5.997 \pm 0.433$ & $5.508 \pm 0.498$ & $8.837 \pm 0.640$ \\
\bottomrule
\end{tabular*}
\end{table*}

%% file: tables/fixed_density_results.tex
\begin{table}[t]
\centering
\footnotesize
\setlength{\tabcolsep}{2pt}
\caption{Fixed-density controls and MAAS on 60 test CADs per family. All models share training and final-mesh budgets. Physical error is von-Mises error for PlateHoles and heat-flux-magnitude error for Bracket3D. Errors are percentages. Generation time averages four interleaved repeats per CAD on one GPU with eight CPU threads, from prepared inputs to a final mesh.}
\label{tab:supp:fixed_density}
\begin{tabular*}{\columnwidth}{@{\extracolsep{\fill}}llrrrr@{}}
\toprule
Scenario & Placement & Points & ZZ & Physical & Time (s) \\
\midrule
PlateHoles & MAAS & 10,000 & 5.577 & 7.690 & 0.473 \\
 & Fixed & 10,000 & 5.688 & 7.755 & 0.426 \\
 & Fixed & 20,000 & 5.575 & 7.625 & 0.543 \\
 & Fixed & 50,000 & 5.514 & 7.612 & 0.916 \\
\midrule
Bracket3D & MAAS & 10,000 & 7.113 & 4.317 & 0.534 \\
 & Fixed & 10,000 & 7.919 & 4.883 & 0.480 \\
 & Fixed & 20,000 & 7.738 & 4.895 & 0.608 \\
 & Fixed & 50,000 & 7.615 & 4.745 & 0.986 \\
\bottomrule
\end{tabular*}
\end{table}

%% file: tables/support_count_results.tex
\begin{table}[t]
\centering
\footnotesize
\setlength{\tabcolsep}{2pt}
\caption{Movable sizing points versus dense fixed support at shared final-mesh budgets. Errors are percentages. Physical error is von-Mises error for PlateHoles and heat-flux-magnitude error for PerfBeam. Forward time averages three CADs and three repeats with a resident model.}
\label{tab:supp:point_count}
\begin{tabular*}{\columnwidth}{@{\extracolsep{\fill}}lllrrr@{}}
\toprule
Scenario & Placement & Points & ZZ & Physical & ms \\
\midrule
PlateHoles & Moved & 3,000 & 5.755 & 7.342 & 25.97 \\
 & Moved & 5,000 & 5.669 & 7.508 & 32.59 \\
 & Moved & 10,000 & 5.577 & 7.690 & 57.53 \\
 & Fixed & 10,000 & 5.688 & 7.755 & 31.37 \\
\midrule
PerfBeam & Moved & 3,000 & 7.294 & 4.482 & 25.54 \\
 & Moved & 5,000 & 7.020 & 4.262 & 33.29 \\
 & Moved & 10,000 & 6.858 & 3.946 & 55.77 \\
 & Fixed & 10,000 & 7.728 & 4.862 & 30.02 \\
\bottomrule
\end{tabular*}
\end{table}